\pdfoutput=1
\documentclass[11pt]{article}

\usepackage{arxiv}

\usepackage[utf8]{inputenc}
\usepackage[T1]{fontenc}
\usepackage{amsmath,amssymb,amsthm,mathtools}
\usepackage{thmtools}
\usepackage{thm-restate}
\usepackage{booktabs}
\usepackage{multirow}
\usepackage{nicefrac}
\usepackage{microtype}
\usepackage{graphicx}
\usepackage{xcolor}
\usepackage[round]{natbib}
\usepackage{url}
\usepackage[colorlinks=true,citecolor=blue!60!black,linkcolor=blue!60!black,urlcolor=blue!60!black]{hyperref}
\usepackage[capitalize,noabbrev]{cleveref}
\usepackage{flafter}
\usepackage{placeins}
\usepackage{enumitem}

\definecolor{symbg}{HTML}{F6F7F8}
\definecolor{symbar}{HTML}{4B5563}

\hypersetup{
  pdfauthor={Weiye Yuan, Xue Yuan, Zishuo Guo},
  pdftitle={Two Vectors per Token: Exact Gradient Accumulation for Mixture-of-Experts},
  pdfsubject={Preprint},
  pdfcreator={LaTeX},
  pdfproducer={pdfTeX}
}
\pdftrailerid{}

\newcommand{\lead}[1]{\noindent{\bfseries #1}}
\newcommand{\leadin}[1]{{\bfseries #1}}

\newsavebox{\cleanresultbox}
\newenvironment{resultbox}{%
  \par\smallskip\noindent
  \begin{lrbox}{\cleanresultbox}%
  \begin{minipage}{\dimexpr\linewidth-19.6pt\relax}%
}{%
  \end{minipage}%
  \end{lrbox}%
  \setlength{\fboxsep}{4.5pt}%
  \hbox{{\color{symbar}\vrule width 1.6pt}\colorbox{symbg}{\hspace{4.5pt}\usebox{\cleanresultbox}\hspace{4.5pt}}}%
  \par\smallskip
}

\declaretheoremstyle[
  spaceabove=2pt,
  spacebelow=2pt,
  headfont=\bfseries,
  bodyfont=\normalfont,
  headpunct={.},
  postheadspace=0.5em
]{cleanthm}

\declaretheorem[style=cleanthm,name=Corollary]{corollary}
\theoremstyle{definition}

\theoremstyle{remark}
\newtheorem{remark}{Remark}

\newsavebox{\cleanfitbox}
\let\plaintabular\tabular
\let\endplaintabular\endtabular
\newcommand{\fittabular}{%
  \renewenvironment{tabular}[2][c]{%
    \begin{lrbox}{\cleanfitbox}\plaintabular[##1]{##2}%
  }{%
    \endplaintabular\end{lrbox}%
    \ifdim\wd\cleanfitbox>\linewidth
      \resizebox{\linewidth}{!}{\usebox{\cleanfitbox}}%
    \else
      \usebox{\cleanfitbox}%
    \fi
  }%
}

\newcommand{\dff}{d_{\mathrm{ff}}}
\newcommand{\bmeta}{b_{\mathrm{meta}}}
\newcommand{\GA}{\mathrm{GA}}
\newcommand{\Nfull}{N_{\mathrm{Full}}}
\newcommand{\Nlite}{N_{\mathrm{Lite}}}
\newcommand{\Ncyc}{N_{\mathrm{cyc}}}
\newcommand{\Ndim}{N_{\mathrm{dim}}}
\newcommand{\tmarg}{t_{\mathrm{marg}}}
\newcommand{\tgram}{t_{\mathrm{gram}}}

\title{Two Vectors per Token:\\Exact Gradient Accumulation for Mixture-of-Experts}

\renewcommand{\headeright}{Preprint}
\renewcommand{\undertitle}{Preprint}
\renewcommand{\shorttitle}{FactorGrad-MoE}

\author{%
  Weiye Yuan \qquad Xue Yuan\thanks{Corresponding author. Email: \texttt{xyuan@bjtu.edu.cn}.} \qquad Zishuo Guo \\
  School of Automation and Intelligence, Beijing Jiaotong University, Beijing, China \\
  \texttt{xyuan@bjtu.edu.cn}
}

\date{}

\begin{document}
\maketitle
\setcounter{footnote}{0}

\begin{abstract}
Mixture-of-experts models route each token to a few experts, yet standard training stores gradients for all experts.
What must we keep between microbatches to recover the exact gradient?
In a SwiGLU layer, the selected experts share the token's input and receive scaled copies of the same output gradient.
FactorGrad stores these two vectors once per token per layer, along with routing choices and weights, then reconstructs gradients one layer at a time.
For a single layer with independently varying inputs and output gradients, we prove a matching lower bound.
Under the stated routing conditions and for almost all expert weights, any exact, locally Lipschitz decoder needs at least as many real coordinates as the two vectors contain.
A variant for exact clipping beats dense accumulation in four layer replays, where dense accumulation uses up to 6.8 times as much incremental GPU memory.
We fine-tune Qwen3-30B on one GPU with four microbatches of 512 tokens per step.
Across three paired seeds, our lightweight variant averages a 2.45-fold speedup over two-slot pinned CPU offloading and reduces peak step-end process memory by 59\,GiB.
Both methods average 94.17 percent accuracy on GSM8K.
Gradient memory should scale with tokens, not experts.
\end{abstract}


\section{Introduction}
\label{sec:intro}

In mixture-of-experts (MoE) language models, a router sends each token to a small subset of expert networks \citep{shazeer_2017_moe}, yet standard gradient accumulation maintains a dense gradient buffer for every expert.
In Qwen3-30B, for example, the router selects eight of 128 experts in each layer and assigns a weight to each output \citep{qwen3_2025}.
This mismatch raises a basic question: what information about each token must be retained until the weight update to recover the exact gradient?

Consider a training step that processes four microbatches of 512 tokens each on a single GPU.
Standard training releases a microbatch's activations after its backward pass but must preserve its contribution to the update.
Gradient accumulation adds this contribution to a running sum for every weight, with the model held fixed throughout the step.
Each token visits only a few experts, but together the tokens may reach all of them.

However finely the batch is divided, dense gradient arrays across all Qwen3-30B expert layers occupy 54\,GiB at two bytes per weight.
This figure excludes the weights themselves and any temporary arrays.
Offloading the running sums to host memory frees GPU memory but requires transfers for each microbatch \citep{zero_offload_ren_2021}.
Updating weights within each backward pass can free gradients early \citep{lomo_2024,sonar_moe_2026}, but later microbatches then see a different model.

\begin{figure}[htbp]
\centering
\includegraphics[width=\linewidth]{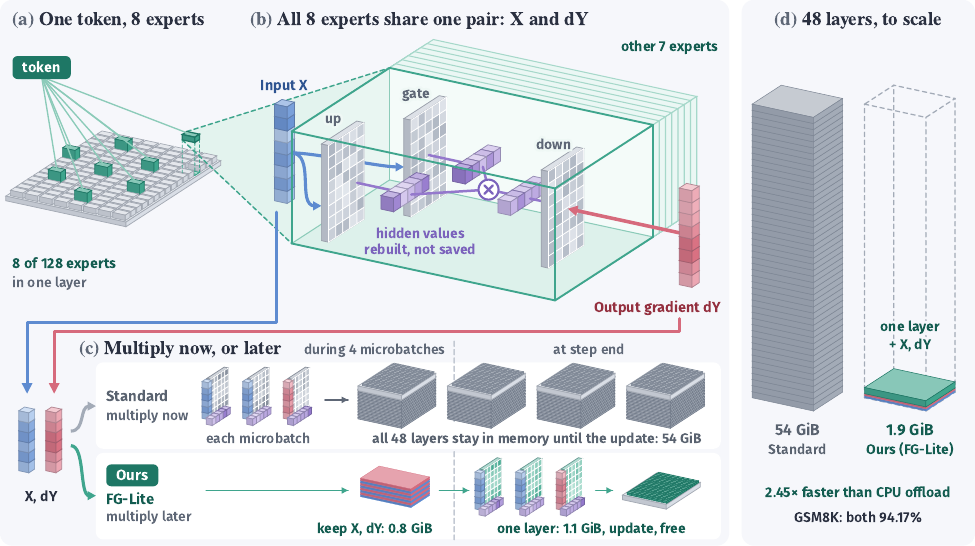}
\caption{\textbf{Save the two ends of an expert and rebuild its middle.} (a, b) Eight experts share $X$ and $dY$, up to routing weights. (c) Standard accumulation keeps products; our FG-Lite keeps vectors (stacks not to scale). (d) Calculated storage for $4\times512$ tokens, with routes; speed and mean accuracy are measured over three seeds.}
\label{fig:teaser}
\end{figure}

Because the optimizer needs only the final sum, it suffices to store the vectors that generate it and defer their multiplication.
As Figure~\ref{fig:teaser}(b) illustrates for one token, all eight selected experts transform the same input vector with their own weights.
The router combines the outputs into a weighted sum, so each expert receives the same gradient scaled by its own routing weight.

FactorGrad stores this pair once per token per layer, together with the expert identities and routing weights needed to reproduce each visit.
The weights stay fixed during accumulation, so the intermediate values inside each gated expert can be reconstructed when its gradient is required.
Our lightweight variant, FG-Lite, does this one layer at a time, while FG-Full saves intermediate vectors for each visit to avoid repeating the computation.
DeepSpeed can also postpone gradient products, but its staging buffers keep the inputs to these products separately for each expert \citep{rasley_2020_deepspeed}.\footnote{DeepSpeed \texttt{MoeDeferredDwStaging}, pull request 9114, merged in v0.20.4.}
Because FG-Lite shares both vectors across experts, each additional visit by a token costs only a routing entry.

To test whether a smaller record could suffice, we fix the routing and perturb each coordinate of the two vectors in turn.
If the first-order changes in the gradients are linearly independent, any exact, locally Lipschitz decoder needs at least as many real coordinates.
For every fixed expert selection in our example with nonzero routing weights, we prove this independence for almost all expert weights, inputs and output gradients.

We time complete four-microbatch steps, including reconstruction and the optimizer update.
Across three paired seeds, FG-Lite averaged a 2.45-fold speedup over two-slot offloading when fine-tuning Qwen on one GPU.

\begin{itemize}[leftmargin=1.4em,itemsep=1.5pt,topsep=1.5pt,parsep=0pt]
\item \leadin{What must be retained?} We show when the shared pair is minimal and when heavily used narrow experts can save more if each token visits just one.
\item \leadin{How can gradients be clipped exactly?} We compute expert gradient norms directly from stored rows and switch busy experts to dense storage when it saves space.
\item \leadin{When is this beneficial?} We compare complete training steps against transfers that overlap with computation and identify when a larger microbatch reverses the speed advantage.
\end{itemize}

\section{How One Token Contributes to an Update}
\label{sec:background}

\lead{One step.} Over the four microbatches in our Qwen instruction runs, $N=2{,}048$ tokens contribute to a single update.
We write $\GA$ for the microbatch count and $t_e$ for the number of tokens that visit expert $e$ over that step.
The two rows of length $d$ for token $i$ are its input $X_i$ and the gradient (adjoint) $dY_i=\partial\mathcal L/\partial Y_i$ at the layer output.

\lead{One expert.} A SwiGLU expert uses a gate to control how much of each hidden coordinate reaches the output \citep{shazeer_2020_glu}.
The gate and up matrices $W_g,W_u\in\mathbb R^{d\times f}$ map the same input to rows $G=X_iW_g$ and $U=X_iW_u$ of hidden width $f$.
The expert passes $G$ through the smooth gate function $\varphi$ (SiLU) and multiplies coordinate by coordinate to obtain $H=\varphi(G)\odot U$.
Its down matrix $W_d\in\mathbb R^{f\times d}$ then mixes these hidden coordinates to produce an output of the original width.
For the $k$ experts selected from $E$, the router forms $Y_i=\sum_{e\in R_i}p_{i,e}H_{i,e}W_d^{(e)}$, where $R_i$ lists the choices and $p_{i,e}$ their weights.

\lead{One weight matrix.} For a linear projection, each token contributes the outer product of its input vector and the gradient at the projection output.
Storing these two vectors lets us defer the multiplication.

\section{Method and Theory}
\label{sec:method}

We first determine how much must be stored, then derive exact clipping and a storage rule for busy experts.

\subsection{How Much Must Be Stored Until the Update?}
\label{sec:factor}

For each expert $e$, stack the rows of all its visitors across microbatches and mark each stack with subscript $e$.
Multiplying the transpose of one stack by its partner sums the outer products, giving these gradients for fixed routing
\begin{equation}
\nabla W_g^{(e)}=X_e^\top dG_e,\qquad
\nabla W_u^{(e)}=X_e^\top dU_e,\qquad
\nabla W_d^{(e)}=H_e^\top Z_e,
\label{eq:factor}
\end{equation}
where $Z_e$ stacks $p_{i,e}dY_i$ and the chain rule gives $dH_e=Z_e(W_d^{(e)})^\top$, $dG_e=dH_e\odot U_e\odot\varphi'(G_e)$ and $dU_e=dH_e\odot\varphi(G_e)$.
For one token in Qwen3-30B, $X_i$ supplies sixteen gate and up products, and $dY_i$ supplies eight scaled rows.

\lead{When do the rows save memory?} Call the saved rows and routes a packet, with $b_w$ bytes per scalar and $\bmeta=8$ metadata bytes per visit.
FG-Lite costs $c_{\mathrm{Lite}}=2db_w+k\bmeta$ bytes per token, while FG-Full also stores $(dG,dU,H)$ per visit for $c_{\mathrm{Full}}=(2d+3kf)b_w+k\bmeta$.
Dividing the dense layer cost $D=3Edfb_w$ by the chosen cost $c$ gives the break-even token counts $N^\star\in\{\Nfull,\Nlite\}$,
\begin{equation}
\Nfull=\frac{3E\,d\,f\,b_w}{(2d+3k\,f)\,b_w+k\,\bmeta},\qquad
\Nlite=\frac{3E\,d\,f\,b_w}{2d\,b_w+k\,\bmeta}.
\label{eq:crossover}
\end{equation}

The first rebuilt layer must fit alongside every packet, so the ideal peak across $L$ layers has a stricter limit.
Proposition~\ref{prop:factor} states when reconstruction gives the exact sum and counts this overlap (Appendix~\ref{app:factor}).
\begin{resultbox}
\begin{restatable}[Double-shared factorization and storage]{proposition}{propfactor}
\label{prop:factor}
Under fixed routing and real arithmetic, Eq.~\eqref{eq:factor} on concatenated packets equals the exact multi-microbatch gradient. FG-Full packets determine it alone, and FG-Lite packets determine it with unchanged weights. Packets beat dense per-layer storage if and only if $N<N^\star$. For $L$ layers with the same $N,c,D$, all packets live at first rebuild, and one reconstructed layer at a time, the ideal gradient-array peak is $LNc+D$, giving $R_{\mathrm{ideal}}(N)=L/(1+LN/N^\star)>1$ iff $N<(1-1/L)N^\star$.
\end{restatable}
\end{resultbox}

Table~\ref{tab:crossovers} gives the largest token counts that save memory, whose underlying thresholds scale with $E/k$ at fixed $(d,k,kf)$ and byte widths (Corollary~\ref{cor:granularity}).

\begin{table}[htbp]
\centering
\caption{\textbf{The cyclic optimality bound exceeds every FG-Lite storage crossover.} BF16 expert gradients with eight metadata bytes per route. Token limits mark strict per-layer savings; the last column gives ideal 32K-token peak cuts including one rebuilt layer.}
\label{tab:crossovers}
\small
\setlength{\tabcolsep}{5.2pt}
\begin{tabular}{@{}lrrrrr@{}}
\toprule
Model & Dense (GiB) & Full limit & Lite limit & Cyclic bound & 32K Lite cut \\
\midrule
OLMoE-1B-7B & 12.0 & 14,027 & 97,541 & \textbf{98,224} & 2.51$\times$ \\
DeepSeek-V2-Lite & 26.8 & 18,790 & 134,380 & \textbf{135,058} & 3.54$\times$ \\
Qwen3-30B-A3B & 54.0 & 26,772 & 146,312 & \textbf{147,336} & 4.09$\times$ \\
Qwen3.6/4-35B-A3B & 60.0 & 49,056 & 195,083 & \textbf{196,448} & 5.18$\times$ \\
Qwen3-235B-A22B & 423.0 & 53,582 & 293,764 & \textbf{294,792} & 8.18$\times$ \\
DeepSeek-V3-671B & 1,218.0 & 177,491 & 784,680 & \textbf{786,249} & 16.95$\times$ \\
\bottomrule
\end{tabular}
\end{table}

\lead{Can we store fewer coordinates?} With the gate fixed, scaling one neuron's up column by any $\alpha>0$ and its down row by $1/\alpha$ leaves its output contribution unchanged.
The loss therefore has zero derivative along this rescaling, which ties the up and down gradients together \citep{kunin_2021_symmetry,marcotte_2023_conservation,tran_2026_conservation}.
\begin{resultbox}
\begin{restatable}[SwiGLU gauge conservation]{lemma}{lemgauge}
\label{lem:gauge}
For every input, adjoint, and route, every expert gradient obeys
\begin{equation}
\operatorname{diag}\bigl((W_u^{(e)})^\top\nabla W_u^{(e)}\bigr)=\operatorname{diag}\bigl(\nabla W_d^{(e)}(W_d^{(e)})^\top\bigr).
\label{eq:gauge}
\end{equation}
Whenever no neuron has $W_{u,:,j}^{(e)}=0$ and $W_{d,j,:}^{(e)}=0$ together, gradients lie in a subspace $\mathcal V_W$ of dimension $Ef(3d-1)$. If every expert receives a token with nonzero router weight, the image spans $\mathcal V_W$ for almost every $W$, so no further linear law exists and none involves $\nabla W_g$.
\end{restatable}
\end{resultbox}

This symmetry bounds the number of independent gradient changes. We next ask when all $2dN$ token coordinates have independent effects.
Fix the expert weights, routes and nonzero routing coefficients, and let $\Phi$ map $(X,dY)$ to the accumulated expert gradients.
Each column of its Jacobian $J$ describes the effect of perturbing one stored coordinate, and the rank counts independent effects.
If all $2dN$ effects are independent, a locally Lipschitz decoder cannot recover every gradient from fewer real coordinates.
Such a decoder bounds changes in the output by a constant times changes in the input within each sufficiently small neighborhood.

\lead{Reading the bound.} For the $2dN$ effects to remain independent, the symmetry requires a step of at most $\Ndim=\lfloor\frac{3}{2}Ef(1-\frac{1}{3d})\rfloor$ tokens.
By cycling groups of tokens through consecutive experts, we construct routes attaining full rank through $\Ncyc=Ef+\lfloor\frac{1}{d+1}\lfloor\frac{d-3}{2}\rfloor Ef\rfloor$ under part~(c2).
Part~(b) explains why sending each token to just one narrow expert can instead permit a smaller record.
\begin{resultbox}
\begin{restatable}[Dimension optimality of FG-Lite and top-1 deficit]{theorem}{thmdimension}
\label{thm:dimension}
(a) \emph{Ceiling.} If no neuron has zero up and down weights together, $\operatorname{rank}J\le\min(2dN,\dim\mathcal V_W)$, and any token subset $T$ has rank at most $f(3d-1)\,\lvert\bigcup_{i\in T}R_i\rvert$.
(b) \emph{Top-1 deficit.} For $k=1$, $f<d$, and nonzero $W_d^{(e)}$ rows, $\operatorname{rank}J\le\sum_e B(t_e)$ where $B(t)=\min\{2dt-(t-f)_+(d-f),\;q(d+2f-q)+f(d-1)\}$ and $q=\min(t,d,2f)$. When each $W_d^{(e)}$ has full row rank, an explicit smooth-decoder packet uses $2dt_e-(t_e-f)_+(d-f)$ scalars per expert, beating FG-Lite once $t_e>f$.
(c) \emph{Full rank.} Fix nonzero routed coefficients. $\operatorname{rank}J=2dN$ on an open dense set of full measure in $(W,X,dY)$ when (c1) $d\ge3$ and there exists $\epsilon(i)\in R_i$ for each token with at most $f$ tokens assigned to any expert, or (c2) routing is our balanced block-cyclic design (or a token deletion or relabelling of it) with $k\ge2$, $d\ge5$, $(k-1)f\ge d$, and $Ef\ge2d+1$, covering every $N\le\Ncyc$.
(d) \emph{Lower bound.} Fix $(W,R,p)$. If $\operatorname{rank}J=r$ at one point, any factorization $\Phi=\Psi\circ\mathcal E$ exact for all independently varying $(X,dY)\in\mathbb R^{2dN}$, with arbitrary encoder into $\mathbb R^{m'}$ and locally Lipschitz decoder, has $m'\ge r$; in both cases of (c), FG-Lite's $2dN$ scalars are optimal for almost every $W$.
\end{restatable}
\end{resultbox}

\begin{figure}[htbp]
\centering
\includegraphics[width=\linewidth]{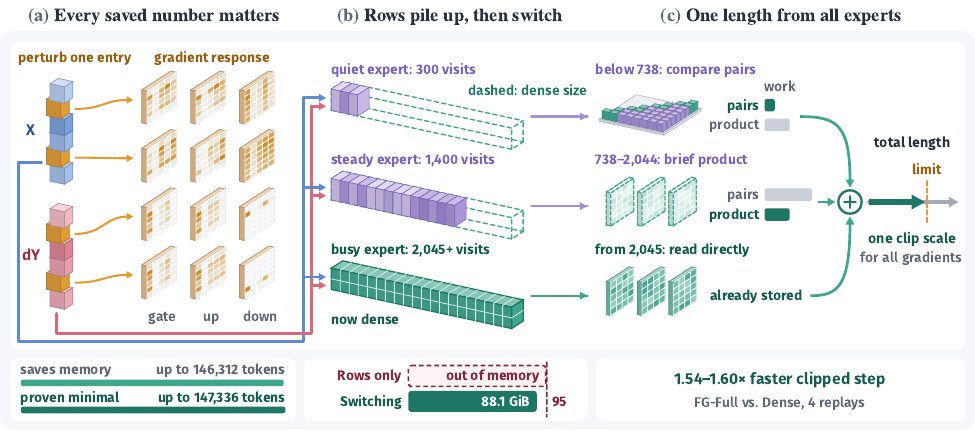}
\caption{\textbf{Follow the saved pair from storage to clipping.} (a) In a toy expert, each entry changes the gradients differently; the Qwen3-30B limit holds for constructed cyclic routes and generic weights. (b) FG-Full rows for one Qwen3-30B expert, lengths to scale. (c) Each norm uses the method with fewer multiply-adds (bars); purple marks pairs across microbatches.}
\label{fig:mechanism}
\end{figure}

Our $2{,}048$ tokens fall inside the guarantee for every fixed route with distinct choices and nonzero coefficients, which extends to $kf=6{,}144$ here (Corollary~\ref{cor:arbitrary}).
For longer steps, it still suffices to assign each token to one chosen expert with at most $f$ assignments per expert.
All 48 layers passed this test on each measured text prefix, including the longest at 8,192 tokens (Appendix~\ref{app:controls}).
On all six shapes, constructed cyclic routes cover every length that saves FG-Lite storage per layer, though balance alone gives no general guarantee (Fig.~\ref{fig:mechanism}(a)).

The lower bound also holds for softmax routing with scores linear in the input.
Corollary~\ref{cor:router} covers softmax over all or selected experts under part~(c) on every realizable region with strict routing choices (Appendix~\ref{app:dimension}).

\subsection{How Can We Clip Before Rebuilding Every Layer?}
\label{sec:gram}

Before the optimizer takes a step, global clipping scales all gradients by one common factor if their combined length exceeds a limit.
Contributions from the first and last microbatches can reinforce or cancel each other, so their individual lengths cannot determine that scale.
For any two outer products, their inner product factors into two similarities, one between input rows and one between derivative rows.
A Gram matrix collects these similarities, including pairs across microbatches, so the squared length of one expert's gradient is
\begin{equation}
\lVert\nabla W_g^{(e)}\rVert_F^2+\lVert\nabla W_u^{(e)}\rVert_F^2+\lVert\nabla W_d^{(e)}\rVert_F^2
=\langle X_eX_e^\top,\;dG_edG_e^\top+dU_edU_e^\top\rangle_F+\langle H_eH_e^\top,\;Z_eZ_e^\top\rangle_F .
\label{eq:gram}
\end{equation}

Since pair counts grow quadratically, forming the gradients temporarily may take fewer operations for a busy expert.
We can choose independently for each expert because both calculations give the same squared length.
\begin{resultbox}
\begin{restatable}[Exact clipping from packets]{proposition}{propgram}
\label{prop:gram}
Eq.~\eqref{eq:gram} is exact for every expert across all microbatches, and any partition of experts between Gram evaluation and direct reconstruction yields the exact expert contribution to the squared global norm. Counting leading unpadded multiply-adds without symmetry savings, the Gram route uses fewer operations iff $0<t_e<\tgram=3df/(2d+3f)$.
\end{restatable}
\end{resultbox}

To get the global length $\sqrt{\sum_e s_e+\lVert g_{\mathrm{rest}}\rVert_2^2}$, we combine each expert's squared length $s_e$ from Eq.~\eqref{eq:gram} with all remaining gradients $g_{\mathrm{rest}}$.
FG-Full's fused GPU routine computes the lower triangle in blocks and sums the contributions without storing a similarity matrix (Appendix~\ref{app:gram}).
Our Qwen instruction runs use FG-Lite, which reconstructs each layer once for the norm and again for the update after the scale is known.

\subsection{When Should a Busy Expert Keep a Dense Buffer?}
\label{sec:hybrid}

Even when a temporary matrix speeds up clipping, keeping that matrix across microbatches may still cost more than the saved rows.
For Qwen in BF16, direct multiplication wins by operation count at 738 visits, while persistent dense storage starts at 2,045 (Table~\ref{tab:a1_constants}, Fig.~\ref{fig:mechanism}(b)).
We call the switch to persistent storage promotion and write $\mathcal M(S)$ for layer bytes when experts in $S$ still use FG-Full.
Once $t_e>\tmarg=3dfb_w/(3fb_w+\bmeta)$, the rows and metadata specific to that expert alone cost more than its dense buffer.
\begin{resultbox}
\begin{restatable}[Marginal promotion and weak dominance]{theorem}{thmhybrid}
\label{thm:hybrid}
For every routing, promoting $e\in S$ with $t_e>\tmarg$ strictly reduces $\mathcal M$ (and $t_e=\tmarg$ never increases $\mathcal M$). Keeping the smaller of $\mathcal M(\{e \colon t_e\le\tmarg\})$ and dense storage guarantees logical payload at most $\min(\mathcal M_{\mathrm{factored}},\mathcal M_{\mathrm{dense}})$. Online, this holds after every check once a layer that falls back to dense stays dense for the step.
\end{restatable}
\end{resultbox}

If the remaining packets still make the layer too large, we keep that layer dense through the update.
The bound covers the data retained after each check and excludes both temporary workspace and growth between checks (Appendix~\ref{app:hybrid}).

\subsection{What Would Multiple Devices Exchange?}
\label{sec:dist}

Devices with identical weights can combine gradients after each microbatch or wait and exchange saved rows at step end.
Passing data around a ring can give each device part of the sum (Reduce-Scatter) or the whole sum (All-Reduce).
\begin{resultbox}
\begin{restatable}[Distributed accounting]{proposition}{propdist}
\label{prop:dist}
Assume $P\ge2$ equal-load ranks, $k$ stored pairs per token, equal byte widths and ideal rings. One end-of-step Reduce-Scatter sends $1/\GA$ as many gradient bytes as one per microbatch. For equal chunks without padding, packet exchange sends fewer bytes than All-Reduce iff $N_{\mathrm{global}}<2N^\star$ and fewer than Reduce-Scatter iff $N_{\mathrm{global}}<N^\star$.
\end{restatable}
\end{resultbox}

Figure~\ref{fig:regime}(c) models exchange and reconstruction without weight gathers, which would reduce the predicted advantage.
Spreading experts across more devices also reduces local reuse (Appendix~\ref{app:dist}). All measured training times use one GPU.

\section{Experiments}
\label{sec:experiments}

We first replay the expert computations in isolation to test whether comparing token pairs actually shortens a clipped step.
We then measure complete steps against offloading and ask whether the choice of storage affects accuracy after training.

\subsection{Experimental Setup}
\label{sec:setup}

\lead{Models.} We run the main full-model comparisons on Qwen3-30B-A3B and OLMoE-1B-7B \citep{olmoe_2024} using the 16-bit floating-point format BF16.
One RTX PRO 6000 Blackwell provides 94.97\,GiB of GPU memory, with separate A100 checks detailed in Appendix~\ref{app:setup}.
To test more expert configurations, we also replay DeepSeek-V2-Lite \citep{deepseek_v2_2024} and the 256-expert Qwen3.6/4-35B-A3B layer shape.

\lead{Comparisons.} Both Dense and the optimized Triton baseline store full gradients on the GPU, with Triton accumulating directly into existing buffers.
Pinned offload transfers gradients through reserved host buffers called slots while the GPU computes, whereas Stream+Clip processes one batch with a separate clipping pass.
We use $S$ for sequence length and \emph{micro} for the total number of tokens in each microbatch.

\lead{Measurements.} We report step time, norm error relative to FP32, incremental GPU memory in replays, and peak PyTorch allocation in training.
Host memory is the peak process resident set size (RSS) sampled at step ends, excluding pages managed by the GPU runtime.
We decode by choosing the most likely next token and score exact answers on GSM8K \citep{cobbe_2021_gsm8k} and MATH-500 \citep{hendrycks_2021_math}.

\subsection{Does Computing the Norm from Rows Save Time?}
\label{sec:replay}

\lead{Fused Gram gives the shortest clipped step} among nine methods on all four workloads, with selected comparisons in Table~\ref{tab:replay}.
We compare whole steps because the dense clipping timer includes scaling while the packet timer stops when the scale is known.
FG-Full with fused Gram achieves a $1.54$ to $1.60$-fold speedup over Dense and also beats in-place Triton and two-pass reconstruction.
With four microbatches on DeepSeek-V2-Lite, Dense uses $6.8$ times as much incremental GPU memory as fused FG-Full (Fig.~\ref{fig:payoff}(a)).

\begin{table}[htbp]
\centering
\caption{\textbf{FG-Full with fused Gram achieves the fastest clipped step in all four replays.} Mean$\pm$SD over 10 steps after 3 warmups on one GPU. Reports clip timer, incremental GPU memory, relative error vs.\ FP32 norm, and speedup over Dense.}
\label{tab:replay}
\footnotesize\renewcommand{\arraystretch}{0.94}
\setlength{\tabcolsep}{5.2pt}
\begin{tabular}{@{}lrrrrr@{}}
\toprule
Method & Step (ms) & Timer (ms) & Mem. (GiB) & Norm err. & vs. Dense \\
\midrule
\multicolumn{6}{@{}l}{\textit{OLMoE-1B-7B, GSM8K, GA=4 ($N=2$K)}} \\
Dense & 473.9$\pm$0.1 & 26.4 & 13.08 & 1.0e-03 & 1.00$\times$ \\
Triton $\beta{=}1$ & 347.3$\pm$0.1 & 26.4 & 12.10 & 1.0e-03 & 1.36$\times$ \\
Full two-pass & 341.3$\pm$0.3 & 50.0 & 2.81 & 2.0e-06 & 1.39$\times$ \\
\textbf{Full fused Gram} & \textbf{307.3$\pm$0.1} & 22.9 & 2.72 & 3.6e-06 & \textbf{1.54$\times$} \\
\midrule
\multicolumn{6}{@{}l}{\textit{OLMoE-1B-7B, GSM8K, GA=8 ($N=4$K)}} \\
Dense & 892.4$\pm$0.4 & 26.4 & 13.08 & 2.1e-03 & 1.00$\times$ \\
Triton $\beta{=}1$ & 644.3$\pm$0.2 & 26.4 & 12.10 & 2.1e-03 & 1.38$\times$ \\
Full two-pass & 596.4$\pm$0.1 & 69.2 & 4.88 & 2.6e-06 & 1.50$\times$ \\
\textbf{Full fused Gram} & \textbf{578.8$\pm$0.2} & 51.4 & 4.69 & 3.7e-06 & \textbf{1.54$\times$} \\
\midrule
\multicolumn{6}{@{}l}{\textit{DeepSeek-V2-Lite, Zipf $\alpha=0.8$, GA=4 ($N=2$K)}} \\
Dense & 894.4$\pm$0.2 & 58.9 & 28.24 & 3.2e-03 & 1.00$\times$ \\
Triton $\beta{=}1$ & 689.2$\pm$0.2 & 58.9 & 26.91 & 3.2e-03 & 1.30$\times$ \\
Full two-pass & 622.9$\pm$0.1 & 80.9 & 4.14 & 1.8e-06 & 1.44$\times$ \\
\textbf{Full fused Gram} & \textbf{574.6$\pm$0.1} & 32.7 & 4.14 & 4.4e-06 & \textbf{1.56$\times$} \\
\midrule
\multicolumn{6}{@{}l}{\textit{DeepSeek-V2-Lite, Zipf $\alpha=0.8$, GA=8 ($N=4$K)}} \\
Dense & 1710.0$\pm$0.5 & 58.9 & 28.24 & 1.5e-04 & 1.00$\times$ \\
Triton $\beta{=}1$ & 1300.1$\pm$0.3 & 58.9 & 26.91 & 1.5e-04 & 1.32$\times$ \\
Full two-pass & 1110.8$\pm$0.2 & 107.5 & 7.26 & 2.3e-06 & 1.54$\times$ \\
\textbf{Full fused Gram} & \textbf{1068.7$\pm$0.1} & 65.0 & 7.26 & 4.3e-06 & \textbf{1.60$\times$} \\
\bottomrule
\end{tabular}
\end{table}

\lead{Sharing rows also matters.} On four-microbatch replays, disabling sharing increases memory by 1.75\,GiB on OLMoE and 2.03\,GiB on DeepSeek-V2-Lite for both two-pass methods (Table~\ref{tab:a4_kernels}).
Fused Gram also wins on the 256-expert shape with shared weights and in the separate comparison restricted to packet methods with distinct weights.
Because floating-point addition depends on order, Table~\ref{tab:a2_numerics} checks reconstruction separately and reports a minimum cosine similarity of 0.999987 against Dense on fixed Qwen inputs.

\subsection{When Is Offloading Faster?}
\label{sec:regime}

\lead{Microbatch size changes the preferred method.} We time a supervised fine-tuning (SFT) schedule with stochastic gradient descent, four transfer workers and sixteen pinned slots.
At matched sizes where both fit, FG-Lite is faster and has lower process RSS (Table~\ref{tab:regimes}) but uses 7.4 to 11.9\,GiB more GPU memory.

\begin{table}[htbp]
\centering
\caption{\textbf{FG-Lite beats 16-slot offload below 16K tokens per microbatch.} Qwen3-30B schedules use random tokens except for RLVR (cached GSM8K responses). SFT medians pool two launches. Peak step-end RSS includes warmup (GiB). Chunked-CE Stream+Clip takes 16.74\,s (1.16$\times$ slower).}
\label{tab:regimes}
\small
\setlength{\tabcolsep}{4.6pt}
\begin{tabular}{@{}lrrrrr@{}}
\toprule
Schedule ($S$, micro) & Pinned (s) & FG-Lite (s) & Speedup & Pinned RSS & Lite RSS \\
\midrule
SFT (2K, 4K, GA=4) & 12.97 & \textbf{8.34} & \textbf{1.55$\times$} & 76.8 & \textbf{4.8} \\
SFT (2K, 8K, GA=4) & 16.08 & \textbf{14.18} & \textbf{1.13$\times$} & 76.8 & \textbf{5.5} \\
SFT (8K, 8K, GA=4) & 16.07 & \textbf{15.10} & \textbf{1.06$\times$} & 76.8 & \textbf{4.6} \\
SFT (2K, 16K, GA=2) & \textbf{12.14} & OOM & $\cdot$ & 76.7 & $\cdot$ \\
\midrule
1F1B (512, 512, $M=4$, GA=8) & 19.06 & \textbf{6.23} & \textbf{3.06$\times$} & 76.8 & \textbf{5.7} \\
RLVR (2K, 2K, $G=4$) & 11.88 & \textbf{5.97} & \textbf{1.99$\times$} & 76.9 & \textbf{5.7} \\
RLVR (4K, 4K, $G=4$) & 13.71 & \textbf{8.97} & \textbf{1.53$\times$} & 76.9 & \textbf{5.7} \\
\midrule
Chunked CE (2K, 8K, GA=4) & 15.89 & \textbf{14.49} & \textbf{1.10$\times$} & 76.9 & \textbf{5.7} \\
\bottomrule
\end{tabular}
\end{table}

\begin{figure}[htbp]
\centering
\includegraphics[width=\linewidth]{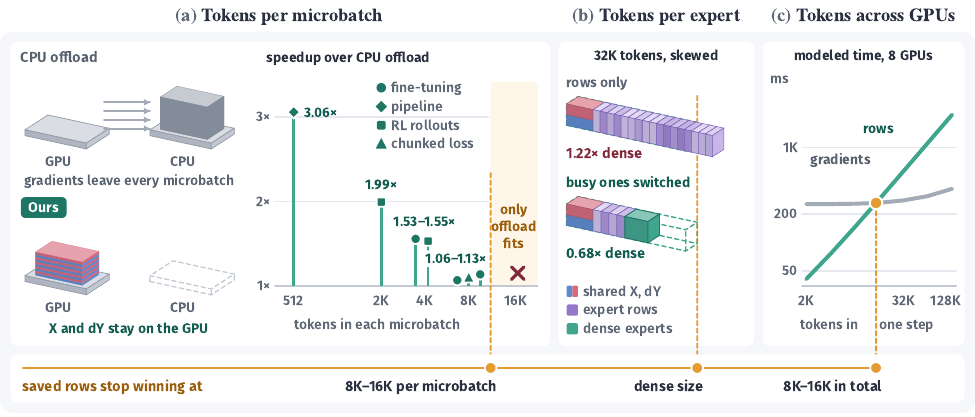}
\caption{\textbf{Saved rows win until too many tokens arrive.} (a) Measured FG-Lite speedups on Qwen3-30B; marker shapes are separate schedules. (b) FG-Full bytes against dense (dashed) before and after busy experts switch (Fig.~\ref{fig:mechanism}(b)). (c) Modeled OLMoE exchange and rebuild against Reduce-Scatter, without weight gathers.}
\label{fig:regime}
\end{figure}

Figure~\ref{fig:regime}(a) shows the speedup shrinking as microbatches grow. We then fix the step at 32K tokens and the sequence length at 2K.
FG-Lite is faster at 8K tokens per microbatch, but only offload fits at 16K.
At that larger size, offload takes 12.14 seconds against FG-Lite's 14.18 seconds with the smaller microbatches.

\lead{FG-Lite also beats offload on other schedules.} It achieves a $3.06$-fold speedup over pinned offload when forward and backward passes alternate across logical stages on one GPU (1F1B).
It is also faster on cached responses scored by a reward function (RLVR), with generation time excluded.
With chunked cross-entropy (CE), which lets the whole batch fit, four-microbatch FG-Lite is still faster than Stream+Clip.
Finer splits can change which experts the router selects in BF16 (Appendix~\ref{app:numerics}).

\subsection{Does the Advantage Survive Adaptive Optimization?}
\label{sec:optimizers}

\begin{figure}[htbp]
\centering
\includegraphics[width=\linewidth]{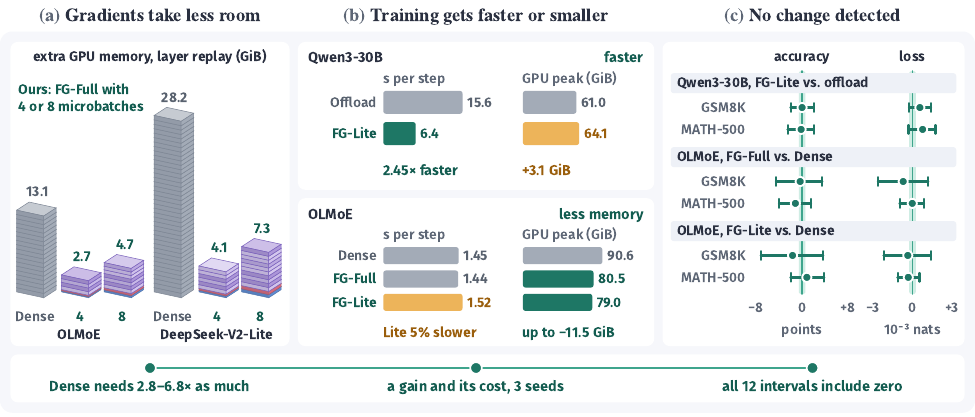}
\caption{\textbf{FactorGrad saves time or memory, with no detected change in accuracy.} (a) Isolated FG-Full replays (blue and red: shared $X$, $dY$; purple: expert rows). (b) Separate training runs, 3-seed means (green: gain; orange: cost; gray: baseline or near-tie). (c) Paired differences with 95\% bootstrap intervals over seeds and items.}
\label{fig:payoff}
\end{figure}

\begin{table}[htbp]
\centering
\caption{\textbf{FG-Lite speeds up four-microbatch Qwen3-30B training.} We average paired ratios for Qwen and divide means for OLMoE. Bold marks the fastest control median per schedule. VRAM is peak PyTorch allocation. Host shows peak step-end RSS (excl.\ managed) or OS drop.}
\label{tab:optimizers}
\footnotesize
\setlength{\tabcolsep}{4.6pt}
\begin{tabular}{@{}lrrrrr@{}}
\toprule
Method & Step (s) & Speedup & VRAM (GiB) & $\Delta$VRAM (GiB) & Host (GiB) \\
\midrule
\multicolumn{6}{@{}l}{\textit{Qwen3-30B Instruct, PagedAdamW8bit (150 steps, 3 seeds)}} \\
Pinned 2-slot & 15.56 & 1.00$\times$ & 60.99 & $\cdot$ & 61.29 \\
\textbf{FG-Lite} & 6.36 & \textbf{2.45$\times$} & 64.11 & \(+3.11\) & 2.11 \\
\midrule
\multicolumn{6}{@{}l}{\textit{OLMoE Instruct, Hybrid FP32 AdamW (500 steps, 3 seeds)}} \\
Dense & 1.45 & 1.00$\times$ & 90.57 & $\cdot$ & $\cdot$ \\
FG-Full & 1.44 & 1.01$\times$ & 80.53 & \(-10.03\) & $\cdot$ \\
FG-Lite & 1.52 & 0.95$\times$ & 79.04 & \textbf{\(-11.53\)} & $\cdot$ \\
\midrule
\multicolumn{6}{@{}l}{\textit{Qwen3-30B control, PagedAdamW8bit (steps 2--4, speed vs.\ 2-slot, host = OS drop)}} \\
GA=4\quad Pinned 2-slot & 16.25 & 1.00$\times$ & 60.99 & $\cdot$ & 117.04 \\
\phantom{GA=4}\quad Pinned 16-slot & 16.13 & 1.01$\times$ & 61.30 & \(+0.31\) & 131.44 \\
\phantom{GA=4}\quad FG-Lite & \textbf{6.46} & 2.52$\times$ & 64.11 & \(+3.11\) & 58.24 \\
\cmidrule{1-6}
GA=1\quad Stream+Clip & \textbf{5.51} & 2.95$\times$ & 69.21 & \(+8.21\) & 58.24 \\
\bottomrule
\end{tabular}
\end{table}

\lead{FG-Lite shortens the complete update.} In the four-microbatch setting, we train all 30.5 billion Qwen parameters with the adaptive optimizer \texttt{PagedAdamW8bit} \citep{dettmers_2022_8bit}.\footnote{Paged states follow the bitsandbytes unified-memory implementation described at \url{https://arxiv.org/abs/2305.14314}.}
Over 150 steps per run, FG-Lite averaged a $2.45\times$ speedup over two-slot pinned offload across three paired seeds (Table~\ref{tab:optimizers}).
Mean peak step-end process RSS fell by 59.18\,GiB while peak GPU allocation rose by 3.11\,GiB.

\lead{Adding transfer slots barely changes step time.} In a separate seed-42 control, median step times over steps 2--4 were 16.25\,s with two slots, 16.13\,s with sixteen and 6.46\,s with FG-Lite.
FG-Lite roughly halved the drop in system-wide \texttt{MemAvailable}.
Processing all 2,048 tokens at once, Stream+Clip was fastest (5.51\,s) and had the largest first-step norm difference from two slots (Appendix~\ref{app:controls}).
On OLMoE with hybrid AdamW \citep{loshchilov_2019_adamw}, both FactorGrad variants saved GPU memory, though FG-Lite was slightly slower than Dense.

\lead{Promotion helps when visits concentrate.}
On Qwen with deliberately skewed routing, promoted FG-Full fits at 20,480 tokens where pure FG-Full runs out of memory.
Extending the step to 24,576 tokens exhausts memory with both FG-Full variants, while FG-Lite still fits (Table~\ref{tab:a3_promotion}).
The storage bound held at all 1,392 full-model checks and across 142,848 replay prefixes (Fig.~\ref{fig:regime}(b)).

\subsection{Does the Storage Choice Affect Accuracy?}
\label{sec:convergence}

We fine-tune the Instruct versions of Qwen and OLMoE for 150 and 500 steps respectively, using three seeds per method.
The first 200 test questions per task share no normalized question text with the training examples (Appendix~\ref{app:setup}).

\begin{table}[htbp]
\centering
\caption{\textbf{No accuracy or loss difference detected across three Instruct seeds.} Strict accuracy (mean$\pm$SD, \%), paired 95\% CIs vs.\ baseline (pp), and VRAM (GiB). 18/18 accuracy, parsing, and loss CIs include zero.}
\label{tab:convergence}
\footnotesize
\setlength{\tabcolsep}{4.0pt}
\begin{tabular}{@{}lrrrrr@{}}
\toprule
Method & GSM8K & MATH-500 & $\Delta$GSM8K (CI) & $\Delta$MATH (CI) & VRAM \\
\midrule
\multicolumn{6}{@{}l}{\textit{Qwen3-30B-A3B-Instruct-2507 (PagedAdamW8bit, 150 steps, 3 seeds)}} \\
Zero-shot & 92.00 & 39.00 & $\cdot$ & $\cdot$ & $\cdot$ \\
Pinned 2-slot & 94.17$\pm$1.04 & 43.83$\pm$0.76 & $\cdot$ & $\cdot$ & 60.99 \\
\textbf{FG-Lite} & 94.17$\pm$1.04 & 43.67$\pm$0.29 & \(+0.00\;[-2.00,+2.00]\) & \(-0.17\;[-2.50,+2.00]\) & 64.11 \\
\midrule
\multicolumn{6}{@{}l}{\textit{OLMoE-1B-7B-0125-Instruct (Hybrid FP32 AdamW, 500 steps, 3 seeds)}} \\
Zero-shot & 43.00 & 18.00 & $\cdot$ & $\cdot$ & $\cdot$ \\
Dense & 45.67$\pm$0.29 & 10.50$\pm$1.00 & $\cdot$ & $\cdot$ & 90.57 \\
FG-Full & 45.33$\pm$1.26 & 9.33$\pm$1.04 & \(-0.33\;[-4.50,+3.50]\) & \(-1.17\;[-4.00,+1.50]\) & 80.53 \\
FG-Lite & 44.00$\pm$4.44 & 11.33$\pm$2.57 & \(-1.67\;[-7.17,+3.67]\) & \(+0.83\;[-2.00,+3.83]\) & \textbf{79.04} \\
\bottomrule
\end{tabular}
\end{table}

\lead{Mean GSM8K accuracy on Qwen is 94.17\% for both FG-Lite and two-slot offload,} lifting accuracy from 92.00\% while reaching 43.67\% versus 43.83\% on MATH-500 (Table~\ref{tab:convergence}).
On OLMoE, Dense, FG-Full, and FG-Lite reach 45.67\%, 45.33\%, and 44.00\% on GSM8K with held-out validation losses agreeing within 0.00071 nats.
All 18 primary paired 95\% bootstrap intervals include zero (Table~\ref{tab:a6_eval_details}); Fig.~\ref{fig:payoff}(c) shows the twelve for accuracy and loss.
After excluding 50 GSM8K pilot items, both Qwen methods average 92.67\% on the remaining 150. All nine sensitivity intervals and 16 base-model intervals including ZAYA1-8B \citep{zaya1_2026} include zero (Appendix~\ref{app:eval_details}).

\section{Related Work}
\label{sec:related}

\lead{What occupies memory between microbatches?}
A model can add experts without a proportional increase in computation because each token visits only a subset of them \citep{fedus_2022_switch,jiang_2024_mixtral,deepseek_v3_2024}.
ZeRO and FSDP divide gradients across devices \citep{zero_rajbhandari_2020,fsdp_zhao_2023}, while GaLore maintains optimizer states in a projected space \citep{zhao_2024_galore}.
Where in-backward optimizers move updates into backpropagation \citep{lomo_2024,adalomo_2024,sonar_moe_2026,forge_2026}, FactorGrad keeps one update and changes what is stored until then.

\lead{Which computations can be deferred?}
Efficient implementations reduce data movement within attention \citep{dao_2022_flashattention} and group tokens by expert to process many small matrix products together \citep{megablocks_gale_2023,rajbhandari_2022_deepspeedmoe,scattermoe_2024}.
Other systems reduce peak activation storage \citep{sonicmoe_2025,moeblaze_2026,pandit_2026_flattening}, circulate tokens or weights among devices \citep{tarafder_2026_relaymoe}, or compute vocabulary scores in smaller pieces \citep{wijmans_2025_cce,liger_2024}.
Pipeline schedules and cached operands defer weight products \citep{zerobubble_2024,mummidi_2026_fp4}, while sharing rows across experts reduces storage during that wait.

\lead{How else are gradient factors used?}
Distributed training can send the factors of a gradient \citep{sfb_xie_2016}, choose a communication strategy separately for each layer \citep{poseidon_zhang_2017} or compress weight transfers \citep{adera_2026}.
The same outer-product structure supports efficient calculations of individual gradient lengths \citep{goodfellow_2015} for clipping each example separately \citep{ghostclip_2022,mixedghost_2022,bookkeeping_2023}.
A single scale for the whole step requires the interactions between examples, including those processed in different microbatches.

\section{Conclusion}
\label{sec:conclusion}

Gradient memory should scale with tokens, not experts.
For each token, FactorGrad stores the layer input, the gradient at the layer output, and the routing choices and weights.
Because the SwiGLU weights stay fixed across microbatches, these records yield exact gradients one layer at a time.
Under our routing conditions, two vectors per token also attain the minimum dimension for exact, locally Lipschitz reconstruction at almost all expert weights.

FG-Full computes exact clipping norms from stored rows; with fused Gram it is fastest in all four main clipped replays, where Dense uses up to 6.8$\times$ as much incremental memory.
On one GPU, FG-Lite fine-tunes Qwen3-30B 2.45$\times$ faster than two-slot pinned offload across three paired seeds, lowers peak step-end process RSS by 59\,GiB, and reaches the same mean GSM8K accuracy of 94.17\%.

\emph{Scope and future work.} Dense buffers remain preferable for very long token steps or high-way expert parallelism, while offloading leaves more GPU headroom for very large microbatches.
Extending the dimension bound to biased sigmoid routers, evaluating multi-node packet exchange, and integrating fused clipping into end-to-end FG-Lite training remain promising next steps (Appendices~\ref{app:proofs} and~\ref{app:additional}).

\clearpage

\bibliographystyle{plainnat}
\bibliography{references}

\FloatBarrier
\appendix
\makeatletter
\setlength{\@fptop}{0pt}
\setlength{\@fpsep}{10pt}
\setlength{\@fpbot}{0pt plus 1fil}
\makeatother
\setcounter{table}{0}
\setcounter{figure}{0}
\renewcommand{\thetable}{A\arabic{table}}
\renewcommand{\thefigure}{A\arabic{figure}}
\renewcommand{\theHtable}{appendix.\arabic{table}}
\renewcommand{\theHfigure}{appendix.\arabic{figure}}

\begin{resultbox}
\lead{Appendix Contents.}\quad
\emph{Appendix~\ref{app:proofs}} provides the Notation Bridge, architectural constants, and complete proofs of Propositions~\ref{prop:factor} to~\ref{prop:dist}, Lemma~\ref{lem:gauge}, Theorems~\ref{thm:dimension} and~\ref{thm:hybrid}, and Corollaries~\ref{cor:granularity} to~\ref{cor:streaming}.\quad
\emph{Appendix~\ref{app:setup}} details recorded configurations, revision identifiers, data processing, and evaluation procedure.\quad
\emph{Appendix~\ref{app:additional}} reports numerical parity, skew promotion, 256-expert replay, matched controls, distributed modeling, and sensitivity evaluations.
\end{resultbox}

\section{Notation Bridge and Proofs of Main Results}
\label{app:proofs}

This appendix presents complete proofs, assumptions, corollaries, and boundary counterexamples for Sec.~\ref{sec:method}. An FP64 certificate tests Propositions~\ref{prop:factor} to~\ref{prop:dist} and Theorem~\ref{thm:hybrid} on sampled instances, matching complex-step weight gradients to $8.5\times10^{-14}$, router gradients to $2.3\times10^{-13}$, Gram norms to $3.3\times10^{-16}$, and all 160,000 analytical time comparisons without sign errors.

\subsection{Notation Bridge, Assumptions, and Basic Tools}
\label{app:setting}

\lead{Notation Bridge.} Sec.~\ref{sec:method} writes expert hidden width as $f$, crossover limits as $\Nfull,\Nlite$, and $N^\star\in\{\Nfull,\Nlite\}$ with corresponding per-token cost $c\in\{c_{\mathrm{Full}},c_{\mathrm{Lite}}\}$. Here $f\equiv\dff$ and every vector is a row. Let $L,E,d,\dff,N,\GA\ge1$ and $1\le k\le E$ be integers. For a routed pair $(i,e)$ with $e\in R_i$, $G_{i,e}=X_iW_g^{(e)}$, $U_{i,e}=X_iW_u^{(e)}$, $H_{i,e}=\varphi(G_{i,e})\odot U_{i,e}$ with $\varphi(z)=z\,\sigma(z)$, and $Y_i=\sum_{e\in R_i}p_{i,e}H_{i,e}W_d^{(e)}$. The matrices $X,dY\in\mathbb R^{N\times d}$ stack inputs and output adjoints across all $N=\sum_{m=1}^{\GA}n_m$ tokens accumulated on one device; $I_e=\{i \colon e\in R_i\}$ has size $t_e=|I_e|$, $X_e\in\mathbb R^{t_e\times d}$ stacks rows $I_e$ of $X$, $G_e,U_e,H_e,dG_e,dU_e\in\mathbb R^{t_e\times\dff}$, and $Z_e\in\mathbb R^{t_e\times d}$ has rows $p_{i,e}\,dY_i$. Write $D=3Ed\dff b_w$, $c_{\mathrm{Full}}=(2d+3k\dff)b_w+k\bmeta$, and $c_{\mathrm{Lite}}=2db_w+k\bmeta$. Table~\ref{tab:a1_constants} lists $\Ndim$, $k\dff$, $\tgram$, $\tmarg$, and 2K peak cuts for all six shapes.

\lead{Assumptions.}
\begin{itemize}[leftmargin=1.4em,itemsep=1pt,topsep=1pt,parsep=0pt]
\item \leadin{A1 (fixed routing).} Derivatives hold every $R_i$ fixed (top-$k$ selection is locally constant away from ties). Router weights $p_{i,e}$ enter as separate scalars with no normalization constraint until Corollary~\ref{cor:router}.
\item \leadin{A2 (accumulation).} $\mathcal L=\sum_m\mathcal L_m$ over microbatches (loss scaling is included in $dY$) with fixed, untied, bias-free expert weights affecting $\mathcal L$ only through $Y$. Shared experts keep ordinary dense gradients.
\item \leadin{A3 (real arithmetic).} Identities hold over $\mathbb R$.
\item \leadin{A4 (storage).} Byte widths $b_w,\bmeta$ are positive ($b_w=2$ in BF16; $\bmeta=8$ bytes for \texttt{int16} expert id, \texttt{int32} token id, BF16 router weight). Exact fixed-$k$ accounting assumes $k$ stored pairs per token and excludes allocator rounding; omitted null slots charge actual stored pairs $K=\sum_i|R_i|\le kN$ (or padded lengths if stored), making fixed-$k$ counts upper bounds.
\end{itemize}

\lead{Basic tools.} Write $\langle A,B\rangle_F=\mathrm{tr}(A^\top B)$.
\begin{itemize}[leftmargin=1.4em,itemsep=1pt,topsep=1pt,parsep=0pt]
\item \leadin{T1 (cyclic trace).} $\mathrm{tr}(PQ)=\mathrm{tr}(QP)$ for conformable $P,Q$.
\item \leadin{T2 (factor shift).} $\langle A,BC\rangle_F=\langle B^\top A,C\rangle_F=\langle AC^\top,B\rangle_F$ by regrouping and T1.
\item \leadin{T3 (row stacking).} For matched row partitions, $A^\top B=\sum_m A_m^\top B_m$, invariant under any row permutation $\Pi$.
\item \leadin{T4 (ring collectives).} For a buffer of $S$ bytes including any padding, split into $P$ equal chunks, each rank sends $\frac{P-1}{P}S$ bytes in Ring Reduce-Scatter or Ring All-Gather (output size $S$) and twice that in Ring All-Reduce \citep{patarasuk_2009_allreduce}.
\end{itemize}

{\fittabular\begin{table}[htbp]
\centering
\caption{\textbf{Exact dimension ceilings, unconditional windows, and per-expert switches.} Companion to Table~\ref{tab:crossovers} under BF16 ($b_w{=}2$, $\bmeta{=}8$): dimension ceiling $N_{\mathrm{dim}}$, Hall window $k\dff$, Gram switch $\tgram$, promotion threshold $\tmarg$, and 2K-token FG-Lite peak cut.}
\label{tab:a1_constants}
\footnotesize
\setlength{\tabcolsep}{5.0pt}
\begin{tabular}{@{}lrrrrr@{}}
\toprule
Model & $N_{\mathrm{dim}}$ & $k\dff$ & $\tgram$ & $\tmarg$ & 2K Lite cut \\
\midrule
OLMoE-1B-7B & 98,288 & 8,192 & 877.7 & 2,045.3 & 12.0$\times$ \\
DeepSeek-V2-Lite & 135,146 & 8,448 & 1,039.8 & 2,046.1 & 18.6$\times$ \\
Qwen3-30B-A3B & 147,432 & 6,144 & 737.3 & 2,044.5 & 28.7$\times$ \\
Qwen3.6/4-35B-A3B & 196,576 & 4,096 & 558.5 & 2,042.7 & 28.2$\times$ \\
Qwen3-235B-A22B & 294,888 & 12,288 & 1,474.6 & 4,092.4 & 56.8$\times$ \\
DeepSeek-V3-671B & 786,395 & 16,384 & 2,150.4 & 7,163.3 & 50.4$\times$ \\
\bottomrule
\end{tabular}
\end{table}
}

\subsection{Factorization, Storage Crossovers, and Granularity}
\label{app:factor}

We restate Proposition~\ref{prop:factor} and derive each gradient by taking first variations of the layer output.

\begin{resultbox}
\propfactor*
\end{resultbox}

\begin{proof}[Proof of Proposition~\ref{prop:factor}]
Let $\delta\mathcal L=\langle dA,\delta A\rangle_F$ to first order for any array $A$, and define $dH_{i,e}=p_{i,e}\,dY_i(W_d^{(e)})^\top$, $dG_{i,e}=dH_{i,e}\odot U_{i,e}\odot\varphi'(G_{i,e})$, and $dU_{i,e}=dH_{i,e}\odot\varphi(G_{i,e})$. By A1, $R_i$ is fixed, so the first variation of $Y_i$ expands as:
\begin{align*}
\delta Y_i &= \sum_{e\in R_i}\bigl(p_{i,e}\,\delta H_{i,e}\,W_d^{(e)}+p_{i,e}\,H_{i,e}\,\delta W_d^{(e)}+\delta p_{i,e}\,H_{i,e}\,W_d^{(e)}\bigr) && \text{(by A1)}, \\
\nabla W_d^{(e)} &= \sum_{i\in I_e} H_{i,e}^\top (p_{i,e}\,dY_i) = H_e^\top Z_e, \qquad \Bigl(\frac{\partial\mathcal L}{\partial p_{i,e}}\Bigr)_{\mathrm{routed}} = \langle dY_i(W_d^{(e)})^\top, H_{i,e}\rangle && \text{(by T2 and T3)}, \\
\delta H_{i,e} &= \varphi'(G_{i,e})\odot U_{i,e}\odot \delta G_{i,e} + \varphi(G_{i,e})\odot \delta U_{i,e} && \text{(product rule)}, \\
\nabla W_g^{(e)} &= \sum_{i\in I_e} X_i^\top dG_{i,e} = X_e^\top dG_e, \qquad \nabla W_u^{(e)} = \sum_{i\in I_e} X_i^\top dU_{i,e} = X_e^\top dU_e && \text{(by T2 and T3)}.
\end{align*}
By A2, expert weights stay constant across microbatches, so summing microbatch gradients merges via T3 into single products on concatenated packets in any row order. Because $X_i$ is shared across $W_g$ and $W_u$ for all $k$ routed experts ($2k$ operand uses) and $dY_i$ across those $k$ experts, one copy of each per token suffices. FG-Lite recomputes $G_e,U_e,H_e,dH_e,dG_e,dU_e$ identically from unchanged weights. Under A4, one token costs $c$ bytes against dense layer cost $D$, so $Nc<D\iff N<D/c=N^\star$. For $L$ layers with the same $N,c,D$, all packets live at first rebuild ($j=1$), and one reconstructed layer at a time, peak gradient-array storage is $LNc+D$ and $R_{\mathrm{ideal}}(N)=LD/(LNc+D)=L/(1+LN/N^\star)$, exceeding $1$ iff $N<(1-1/L)N^\star$.
\end{proof}

\begin{corollary}[Granularity scaling]
\label{cor:granularity}
At fixed active width $A=k\dff$, $\Nfull=(E/k)\,\psi$ with $\psi=3dAb_w/((2d+3A)b_w+k\bmeta)$ and $\Nlite=(E/k)\cdot 3dAb_w/(2db_w+k\bmeta)$, so both crossovers scale in exact proportion to $E/k$ at fixed $(d,A,k)$ and byte widths.
\end{corollary}
\begin{proof}
Substituting $\dff=A/k$ into Eq.~\eqref{eq:crossover} factors out $E/k$ directly. For discrete splits let the integer $m>1$ divide $\dff$: replacing $(E,k,\dff)\mapsto(mE,mk,\dff/m)$ keeps $E/k$ fixed while growing $k\bmeta$ and lowering $\psi$, whereas replacing $(E,\dff)\mapsto(mE,\dff/m)$ at fixed $k$ and total width leaves $D$ fixed and raises $\Nfull$ toward its continuous-width limit $\Nlite$.
\end{proof}

\begin{remark}[Measured vs.\ ideal peaks and double-sharing isolation]
\label{rem:peaks}
If measured incremental peaks add workspaces $W_D,W_F$ to $LD$ and $LNc+D$, then for positive measured peaks $R_{\mathrm{meas}}=(LD+W_D)/(LNc+D+W_F)$ satisfies $R_{\mathrm{meas}}<R_{\mathrm{ideal}}$ iff $W_D<R_{\mathrm{ideal}}W_F$, and $R_{\mathrm{meas}}>L$ iff $W_D>L(LNc+W_F)$. Without sharing $X$ and $dY$ across experts, per-token storage for $k$ separate routed pairs rises to $k(2d+3\dff)b_w+k\bmeta$ (Full) or $2kdb_w+k\bmeta$ (Lite); across Table~\ref{tab:crossovers}, double-sharing alone cuts packet bytes by 1.70$\times$--2.75$\times$ (Full) and 5.97$\times$--7.98$\times$ (Lite). Work scales as $\mu_N=3kNd\dff$ multiply-adds per layer for Dense and FG-Full, $2\mu_N$ for unclipped FG-Lite, and up to $4\mu_N$ for two-pass clipped FG-Lite. For two-matrix ReLU/GELU experts, factors of $3$ become $2$; expert dropout requires replaying saved RNG states during FG-Lite rebuilds.
\end{remark}

\subsection{SwiGLU Gauge Conservation and Dimension Optimality}
\label{app:dimension}

Keep row-vector convention throughout. Index neurons by $n=(e,j)$ with $e(n)=e$ and row vectors $a_n=(W^{(e)}_{g,:,j})^\top$, $b_n=(W^{(e)}_{u,:,j})^\top$, $c_n=W^{(e)}_{d,j,:}\in\mathbb R^{1\times d}$. For $e(n)\in R_i$, write $\alpha_{ni}=X_i\cdot a_n$, $\beta_{ni}=X_i\cdot b_n$, $\gamma_{ni}=dY_i\cdot c_n$, and $p_{ni}=p_{i,e(n)}$. Let $g_n=(\nabla W^{(e)}_{g,:,j})^\top$, $u_n=(\nabla W^{(e)}_{u,:,j})^\top$, and $h_n=\nabla W^{(e)}_{d,j,:}$ be the corresponding gradient rows:
\begin{equation}
g_n=\sum_{i\in I_{e(n)}}p_{ni}\gamma_{ni}\beta_{ni}\varphi'(\alpha_{ni})X_i,\quad
u_n=\sum_{i\in I_{e(n)}}p_{ni}\gamma_{ni}\varphi(\alpha_{ni})X_i,\quad
h_n=\sum_{i\in I_{e(n)}}p_{ni}\varphi(\alpha_{ni})\beta_{ni}\,dY_i .
\label{eq:neuron}
\end{equation}
Fix $(W,R,p)$ for Lemma~\ref{lem:gauge}; for Theorem~\ref{thm:dimension} assume all routed $p_{ni}\ne0$. Let $\Phi(X,dY)=(g_n,u_n,h_n)_n\in\mathbb R^{3Ed\dff}$ with Jacobian $J\in\mathbb R^{3Ed\dff\times 2dN}$. We use five standard facts: \leadin{F1} $\varphi(z)=z/(1+e^{-z})$ extends meromorphically to $\mathbb C$ with simple poles at $z_0=i\pi(2l+1)$ of residue $z_0\ne0$, so $\varphi'(z)=-z_0(z-z_0)^{-2}+O(1)$ has a double pole and no simple pole; for $z\le0$, $\varphi,\varphi',\varphi''=O((1+|z|)e^z)$. \leadin{F2} At $z=1$ with $s=\sigma(1)$, $P_0=\varphi(1)=s$, $P_1=\varphi'(1)=s(2-s)$, $P_2=\varphi''(1)=s(1-s)(3-2s)$, we have $\Delta=P_0P_1+P_0P_2-P_1^2=s^2(1-s)^2>0$. \leadin{F3} A non-identically-zero real-analytic function on a connected open set vanishes only on a closed null set. \leadin{F4} Hall's theorem assigns tokens to routed experts with at most $\dff$ per expert iff $|T|\le\dff|\bigcup_{i\in T}R_i|$ for all $T$, which holds automatically when all $t_e\le k\dff$. \leadin{F5} Locally Lipschitz maps never increase Hausdorff dimension, and a nonempty open subset of $\mathbb R^r$ has dimension $r$.

\begin{resultbox}
\lemgauge*
\end{resultbox}

\begin{proof}[Proof of Lemma~\ref{lem:gauge}]
Each neuron satisfies $b_n\cdot u_n=\sum_{i\in I_{e(n)}}p_{ni}\gamma_{ni}\varphi(\alpha_{ni})\beta_{ni}=c_n\cdot h_n$, giving Eq.~\eqref{eq:gauge}. The linear functionals $\ell_n(g,u,h)=b_n\cdot u_n-c_n\cdot h_n$ have disjoint supports across neurons and are independent iff every $(b_n,c_n)\ne(0,0)$, yielding $\dim\mathcal V_W=3Ed\dff-E\dff=E\dff(3d-1)$.

For completeness, exclude the measure-zero union where any $a_n$, $b_n$, or $c_n$ vanishes, or $a_{n'}=(\mu/\nu)a_n$ for distinct neurons and odd integers $\mu,\nu$. Suppose $\sum_l(\xi_l\cdot g_l+\eta_l\cdot u_l+\zeta_l\cdot h_l)\equiv0$ on the image of $\Phi$ (row vectors $\xi_l,\eta_l,\zeta_l\in\mathbb R^{1\times d}$). Fix neuron $n$ and token $i$ with $e(n)\in R_i$, $p_{ni}\ne0$, and zero all other $dY$ rows. Linearity in $dY_i$ yields for all $x\in\mathbb R^{1\times d}$:
\begin{align*}
\sum_{l \colon e(l)\in R_i}p_{li}\Bigl[\bigl((x\cdot b_l)\varphi'(x\cdot a_l)(x\cdot\xi_l)+\varphi(x\cdot a_l)(x\cdot\eta_l)\bigr)c_l+\varphi(x\cdot a_l)(x\cdot b_l)\zeta_l\Bigr] &= 0.
\end{align*}
Clearing denominators by $\prod_l(1+e^{-x\cdot a_l})^2$ extends this vector identity holomorphically to $\mathbb C^{1\times d}$. Along $x_0+\varsigma v$ ($v\cdot a_n=1$) near a generic point $x_0$ of $\Pi=\{x\in\mathbb C^{1\times d} \colon x\cdot a_n=i\pi\}$, all other neurons stay holomorphic while F1 isolates neuron $n$'s poles. After cancelling nonzero scalar factors, the double-pole equation is $(x_0\cdot b_n)(x_0\cdot\xi_n)c_n=0$ on a dense subset of $\Pi$. Since $b_n,c_n\ne0$ and $\Pi$ misses the origin and spans $\mathbb C^{1\times d}$, this forces $\xi_n=0$. Substituting $\xi_n=0$, the simple-pole equation becomes:
\begin{equation*}
x_0(\eta_n^\top c_n+b_n^\top\zeta_n)=0\quad(x_0\in\Pi)\ \Longrightarrow\ \eta_n^\top c_n+b_n^\top\zeta_n=0\ \Longrightarrow\ \eta_n=\kappa_n b_n,\ \zeta_n=-\kappa_n c_n,
\end{equation*}
where the first implication uses that generic points of $\Pi$ span $\mathbb C^{1\times d}$, and the second picks a coordinate $j$ with $c_{n,j}\ne0$ to solve for $\eta_n$ and substitutes back. Thus every annihilator lies in $\operatorname{span}\{\ell_n\}$, no law involves $\nabla W_g$, and the image spans $\mathcal V_W$.
\end{proof}

\lead{Attribution and GeGLU scope.} Rescaling laws originate with \citet{kunin_2021_symmetry}; maximal Lie-algebra counts were studied by \citet{marcotte_2023_conservation}. \citet{tran_2026_conservation} prove SwiGLU completeness via the double pole of $\varphi'$; their sparse active-set-renormalized softmax theorem assumes $k>1$ and its proof invokes $d>E$, whereas Corollary~\ref{cor:router} has no $d>E$ restriction. Our new results are the exact dimension ceiling, narrow top-1 packet, full-rank constructions, and exact-representation lower bounds in Theorem~\ref{thm:dimension} and Corollaries~\ref{cor:arbitrary} and~\ref{cor:router}. Because exact GELU is entire in $\mathbb C$, pole-based completeness does not transfer to GeGLU, although the rescaling identity and ceiling (a) hold for every smooth gate.

\begin{resultbox}
\thmdimension*
\end{resultbox}

\lead{Block-cyclic routing design.} Write $f=\dff$, $\Lambda=Ef$, $m=\lfloor(d-3)/2\rfloor$, and $M=\lfloor m\Lambda/(d+1)\rfloor$, indexing neurons $0,\dots,\Lambda-1$ cyclically via $n=e(n)f+j$. Place $\Lambda$ \emph{base} tokens (one per neuron $n$, routed to experts $e(n),\dots,e(n)+k-1\pmod E$) and $M$ \emph{extra} tokens $q=0,\dots,M-1$ with start $o_q=\lfloor q\Lambda/M\rfloor$ and arc $\mathcal A_q=\{o_q,\dots,o_q+d\}\pmod\Lambda$ routed to the $k$ consecutive experts starting at $\lfloor o_q/f\rfloor$. Total tokens equal $\Lambda+M=\Ncyc$. Each extra token $q$ \emph{owns} $u_q=o_q$ and $v_q=o_q+d$ (or $o_q+d-1$ if $o_q+d$ is another start). Let $S_n$ collect base token $n$ plus all extras $q$ with $n\in\mathcal A_q$. Under $(k-1)f\ge d$ and $\Lambda\ge2d+1$:
\begin{itemize}[leftmargin=1.4em,itemsep=1pt,topsep=1pt,parsep=0pt]
\item \leadin{C1.} Arcs are routed: $k$ consecutive experts cover at least $(k-1)f+1\ge d+1$ neurons from $o_q$, and $\Lambda\ge2d+1$ keeps them distinct.
\item \leadin{C2--C3.} Starts are $\ge2$ apart since $\Lambda/M\ge(d+1)/m>2$, and $|S_n|\le m+1$ since a window of $d+1$ neurons contains at most $\lceil(d+1)M/\Lambda\rceil\le m$ starts.
\item \leadin{C4--C5.} All $2M$ owned neurons are distinct (no $v_q$ is a start, and equal $v_q$ would place starts within one position), and $S_{u_q}\cap S_{v_q}=\{q\}$ since any other arc covering $u_q$ starts $2$ to $d$ positions earlier and ends before $v_q$.
\item \leadin{Balance.} Each expert serves tokens starting in a window of $kf$ neurons, containing $kf$ base tokens and $\lfloor kfM/\Lambda\rfloor$ or $\lceil kfM/\Lambda\rceil$ extras, so loads differ by at most $1$. Across the six shapes in Table~\ref{tab:crossovers}, this cyclic construction reaches 99.935\%--99.981\% of $\Ndim$ and exceeds every FG-Lite storage crossover.
\end{itemize}

\begin{proof}[Proof of Theorem~\ref{thm:dimension}]
\emph{Part (a).} Every column of $J$ lies in $\mathcal V_W$, and columns of $T$ vanish outside $\bigcup_{i\in T}R_i$, bounding rank by $f(3d-1)|\bigcup_{i\in T}R_i|$ and by the column count $2dN$.

\emph{Part (b).} For $k=1$, expert blocks are disjoint, so ranks add. Fix $e$ and write $t=t_e$. First, perturbations $\delta dY_e$ with rows in $K=\{y \colon y(W_d^{(e)})^\top=0\}$ ($\dim K\ge d-f$) leave $dH_e,dG_e,dU_e$ fixed and act via $(H_e^\top\operatorname{diag}(p))\,\delta dY_e$, whose left factor has rank $\le\min(t,f)$, leaving at least $(t-f)_+(d-f)$ kernel directions. Second, write $r_1=\operatorname{rank}X_e\le\min(t,d)$ and $r_2=\operatorname{rank}[dG_e\ dU_e]\le\min(t,2f)$; variations of $[\nabla W_g^{(e)}\ \nabla W_u^{(e)}]=X_e^\top[dG_e\ dU_e]$ span at most $dr_2+2fr_1-r_1r_2\le q(d+2f-q)$ dimensions, while fixing them leaves $\delta h_n\cdot c_n=0$ ($\le f(d-1)$ dimensions). For fixed full-row-rank $W_d=W_d^{(e)}$, take $V\in\mathbb R^{d\times(d-f)}$ with orthonormal columns spanning $\ker W_d$. For $t\le f$ store $(X_e,Z_e)$; for $t>f$ store $(X_e,S_e=Z_eW_d^\top,C_e=H_e^\top Z_eV)$, using $td+tf+f(d-f)=2dt-(t-f)(d-f)$ scalars. Since $W_d^\top(W_dW_d^\top)^{-1}W_d+VV^\top=I_d$, the smooth decoder recovers $\nabla W_d=H_e^\top S_e(W_dW_d^\top)^{-1}W_d+C_eV^\top$.

\emph{Part (c).} By F3 on $\det(J^\top J)$, one full-rank witness yields full rank on an open dense set of full measure. Choose pairwise distinct $s_i$ and pairwise distinct positive $r_n$, setting $X_i=(1,s_i,\dots,s_i^{d-1})$ and $c_n=(1,r_n,\dots,r_n^{d-1})$, so $w\in\mathbb R^{1\times d}$ acts as a degree-$\le d-1$ polynomial via $X_i\cdot w=w(s_i)$ and $w\cdot c_n=w(r_n)$. In (c1), assign each token a unique neuron $n(i)$ with $S_{n(i)}=\{i\}$; put $S_n=\emptyset$ and $b_n=0$ for unused neurons. In (c2), use the cyclic design. Both give $2|S_n|\le d-1$. Set $dY_i=(1,0,\dots,0)$ for base/assigned tokens; for extra $q$, let $\ell_q(t)=\prod_{n\in\mathcal A_q\setminus\{u_q,v_q\}}(t-r_n)$ and set $dY_q$ to polynomial $1$ (or $t$ if $\ell_q(r_{u_q})=\ell_q(r_{v_q})$) so $\ell_q(r_{u_q})dY_q(r_{v_q})-\ell_q(r_{v_q})dY_q(r_{u_q})\ne0$. Interpolate $b_n$ of degree $<|S_n|$ with $\beta_{ni}=1$ at base tokens, $2$ at owners, $1+\tau$ at other extras. Let $\pi_n(t)=\prod_{i\in S_n}(t-s_i)^2$ and $\mu_n=\min_{i\in I_{e(n)}\setminus S_n}\pi_n(s_i)$, with value $1$ if the set is empty; set $a_n=1-(\lambda+1)\pi_n/\mu_n$. For $\lambda\ge0$, $\alpha_{ni}=1$ on $S_n$ and $\alpha_{ni}\le-\lambda$ on $I_{e(n)}\setminus S_n$. Retained entries of the support Jacobian $J^{\mathrm s}(\lambda,\tau)$ are polynomial in $\lambda$; a maximal minor nonzero at $\lambda=-1$ (where $a_n\equiv1$) stays bounded away from zero for all large $\lambda$, while omitted entries decay exponentially up to polynomial factors by F1.

Let $J^{\mathrm s}(-1,\tau)(\xi,\eta)=0$ with $\xi_i=\delta X_i$, $\eta_i=\delta dY_i$. On any single-token neuron $S_n=\{i\}$ with $\beta_{ni}=\gamma_{ni}=1$:
\begin{align*}
P_1\xi_i+(P_1\delta\gamma+P_1\delta\beta+P_2\delta\alpha)X_i &= 0, &
P_0\xi_i+(P_0\delta\gamma+P_1\delta\alpha)X_i &= 0, \\
P_0\eta_i+(P_1\delta\alpha+P_0\delta\beta)\,dY_i &= 0 && \text{(single-token neuron)},
\end{align*}
so $\xi_i=\nu X_i$ and $\Delta\nu=0$, forcing $\xi_i=\eta_i=0$ by F2 and closing (c1). For (c2), write $\xi_q=\tau\hat\xi_q$ for extra tokens and form $C_n=P_0\delta g_n-P_1\delta u_n$:
\begin{align*}
C_n &= \sum_{i\in S_n}p_{ni}A_{ni}X_i+P_0P_1\sum_{q\in S_n\ \mathrm{extra}}p_{nq}\gamma_{nq}(\beta_{nq}-1)\tau\hat\xi_q = 0, \\
A_{ni} &= P_0P_1(\beta_{ni}-1)\delta\gamma_{ni}+\gamma_{ni}\bigl[P_0P_1\delta\beta_{ni}+(\beta_{ni}P_0P_2-P_1^2)\delta\alpha_{ni}\bigr].
\end{align*}
Take fixed coordinate functionals $\Gamma_{ni}(X_j)=\mathbf 1_{i=j}$ on $S_n$ and linear maps $\Theta_n$ with $\ker\Theta_n=\operatorname{span}\{X_i \colon i\in S_n\}$. Use $\Theta_n C_n/\tau=0$ at owned neurons, $\Gamma_{nq}C_n=0$ for their owners, $\Gamma_{nq}C_n/\tau=0$ for non-owners, and $\Gamma_{nn}C_n=\delta u_n=\delta h_n=0$ for base tokens. The coefficients extend continuously to $\tau=0$: solving at $\tau=0$, the first set gives $\hat\xi_q\in\operatorname{span}\{X_i \colon i\in S_{u_q}\}\cap\operatorname{span}\{X_i \colon i\in S_{v_q}\}=\mathbb RX_q$ (by C3 and C5, as $|S_{u_q}\cup S_{v_q}|\le d$), so $\hat\xi_q=\nu_q X_q$; the second gives $\eta_q(r_{u_q})=\eta_q(r_{v_q})=0$; the third gives $(\eta_q+\frac{\Delta}{P_0P_1}\nu_q dY_q)(r_n)=0$ on the $d-1$ non-owned arc neurons, hence $\eta_q=\chi_q\ell_q-\frac{\Delta}{P_0P_1}\nu_q dY_q$ and a nonsingular $2\times2$ system forcing $\nu_q=\chi_q=0$; base equations then reduce to the single-token case. Injectivity of this limiting linear system persists for small nonzero $\tau$ by continuity of a nonzero minor. For deletions, extend nonzero coefficients arbitrarily to deleted rows and drop their input columns; common relabellings permute coordinates.

\emph{Part (d).} Fix $(W,R,p)$ with $\operatorname{rank}J=r$ at one point. If $\Phi=\Psi\circ\mathcal E$ on all of $\mathbb R^{2dN}$ with locally Lipschitz $\Psi \colon \mathbb R^{m'}\to\mathbb R^{3Ed\dff}$, the inverse function theorem maps a slice neighborhood onto an open set $O\subset\mathbb R^r$ covered by $\varpi\circ\Psi(\mathbb R^{m'})$. Covering $\mathbb R^{m'}$ by countably many compact balls and applying F5 yields $m'\ge r$. Fubini transfers (c) to almost every $W$, attained by FG-Lite.
\end{proof}

\begin{corollary}[Every fixed routing with $N\le k\dff$]
\label{cor:arbitrary}
If $d\ge3$, $1\le N\le k\dff$, $R$ assigns $k$ distinct experts per token (with no balance condition), and routed $p_{i,e}\ne0$, then $\operatorname{rank}J=2dN$ almost everywhere and $m'\ge2dN$ for almost every $W$ for any exact packet with a locally Lipschitz decoder as in Theorem~\ref{thm:dimension}(d).
\end{corollary}
\begin{proof}
Distinct experts per token give $t_e\le N\le k\dff$, so F4 holds and Theorem~\ref{thm:dimension}(c1) and~(d) apply.
\end{proof}

\lead{Input-dependent softmax top-$k$ routers.} For router matrix $W_r\in\mathbb R^{d\times E}$ with columns $w_1,\dots,w_E$, define the strict open routing cell $\Omega_R(W_r)=\{X\in\mathbb R^{N\times d} \colon \min_{e\in R_i}X_i\cdot w_e>\max_{e'\notin R_i}X_i\cdot w_{e'}\ \forall i\}$ (with $\max\emptyset=-\infty$) and $\mathcal W_R=\{W_r \colon \Omega_R(W_r)\ne\emptyset\}$. Normalize $\exp(X_i\cdot w_e)$ over all $E$ experts in (N1) or over $R_i$ in (N2), and let $J^{\mathrm r}$ be the Jacobian of $\Phi^{\mathrm r}_{W,W_r}$ in $(X,dY)$ including all $\partial p_{i,e}/\partial X_i$ terms.

\begin{corollary}[Input-dependent softmax top-$k$ routers]
\label{cor:router}
Under Theorem~\ref{thm:dimension}(c1) or~(c2) with (N1) or~(N2) and no $d>E$ restriction: (i) for every $W_r\in\mathcal W_R$ and almost every $W$, $\operatorname{rank}J^{\mathrm r}=2dN$ almost everywhere on $\Omega_R(W_r)\times\mathbb R^{Nd}$; (ii) the same holds for almost every $(W,W_r)\in\mathbb R^{3Ed\dff}\times\mathcal W_R$, and $\det((J^{\mathrm r})^\top J^{\mathrm r})$ is nontrivial on each connected component of the joint open cell $\mathcal U=\{(W,W_r,X,dY) \colon X\in\Omega_R(W_r)\}$; (iii) for every realizing $W_r\in\mathcal W_R$ and almost every $W$ as in (i), exact factorization on the entire cell $\Omega_R(W_r)\times\mathbb R^{Nd}$ with arbitrary encoder and locally Lipschitz decoder needs $m'\ge2dN$, attained by FG-Lite; (iv) if $d\ge3$, $N\le k\dff$, and $W_r$ has distinct columns, full rank holds almost everywhere on $\mathbb R^{2dN}$ for almost every $W$.
\end{corollary}
\begin{proof}
Each $\Omega_R(W_r)$ is open, convex, connected, and conical: $t\Omega_R(W_r)=\Omega_R(W_r)=\Omega_R(tW_r)$ for all $t>0$. Keeping $R$ fixed and replacing $W_r$ by $tW_r$ extends $F(W,t,X,dY)=\det((J^{\mathrm r})^\top J^{\mathrm r})$ analytically through $t=0$, where $p_{i,e}$ is constant and $J^{\mathrm r}=J$ has full rank a.e. by Theorem~\ref{thm:dimension}(c). Continuity gives a nonvanishing point at some $t^\star>0$, hence a.e. for $t^\star W_r$ by F3. Scaling $W'=(a/t,b/t,c)$ and $X'=tX$ preserves logits $(tX_i)\cdot w_e=X_i\cdot(tw_e)$ and satisfies $J^{\mathrm r}_{W',W_r}(tX,dY)D_i=D_o J^{\mathrm r}_{W,tW_r}(X,dY)$ with $D_i=\operatorname{diag}(tI_{Nd},I_{Nd})$ and $D_o=I_{E\dff}\otimes\operatorname{diag}(tI_d,tI_d,I_d)$, transferring full rank from $t^\star W_r$ back to $W_r$ and proving (i). Tonelli gives joint nullity on $\mathcal U$, and each open connected component has positive measure and thus contains a full-rank point, proving (ii). For~(iii), apply the slice argument of Theorem~\ref{thm:dimension}(d) at an interior full-rank point of $\Omega_R(W_r)\times\mathbb R^{Nd}$. For (iv), distinct columns make tie hyperplanes null; every other $X$ lies in one of finitely many nonempty realized cells satisfying (c1) by Corollary~\ref{cor:arbitrary}, and taking the finite union of null weight sets yields (iv).
\end{proof}

\lead{Realizability, counterexample, and numerical verification.} For $k=E$, any router realizes the unique route. For $k<E$, every cyclic route in (c2) is realized by the unit-circle router $w_e=(\cos\frac{2\pi e}{E},\sin\frac{2\pi e}{E},0,\dots,0)$ (columns permuted to match expert labels, unit inputs at arc midpoints) with cutoff gap $2\sin(\pi k/E)\sin(\pi/E)>0$; whenever $d\ge2k$, choose pairwise distinct real $\tau_e$, and the moment-curve router $w_e=(\tau_e,\dots,\tau_e^{2k},0,\dots,0)$ realizes every $k$-set $S$ simultaneously using the nonconstant coefficients of $-\prod_{e'\in S}(\tau-\tau_{e'})^2$ in increasing degree as the query, padded with zeros. Conversely, at $(E,k,d,f)=(4,2,5,6)$ with 17 tokens on $\{0,1\}$ and 16 on $\{2,3\}$ ($N=33=\Ndim>\Ncyc=28$), part (a) caps total rank at $328<330$. Our CPU verifier confirms Lemma~\ref{lem:gauge} (residual $9.71\times10^{-16}$), exact modular certificates for sampled support Jacobians in (c1)--(c2), plus numerical tests of the full maps (324 fixed-route cases and 46 input-dependent Jacobians; minimum cyclic router-term ratio 19.77\%, zero for renormalized top-1).

\subsection{Exact Clipping from Packets}
\label{app:gram}

\begin{resultbox}
\propgram*
\end{resultbox}

\begin{proof}[Proof of Proposition~\ref{prop:gram}]
For any conformable $A\in\mathbb R^{t\times m},B\in\mathbb R^{t\times n}$, T1 and symmetry of $AA^\top$ give $\lVert A^\top B\rVert_F^2=\mathrm{tr}(A^\top BB^\top A)=\mathrm{tr}(AA^\top BB^\top)=\langle AA^\top,BB^\top\rangle_F$. Applying this identity to $(X_e,dG_e)$, $(X_e,dU_e)$, and $(H_e,Z_e)$ from Eq.~\eqref{eq:factor} and merging the shared $X_eX_e^\top$ term yields Eq.~\eqref{eq:gram}, automatically retaining all cross-microbatch terms $2\langle\nabla W_m,\nabla W_{m'}\rangle_F$. Summing squared norms over any partition between Gram and direct experts yields the exact expert contribution to the squared global norm; adding the squared norm of all remaining parameter gradients before taking the square root reproduces global Euclidean clipping under the same clipping limit and denominator convention as dense clipping.

Counting full unpadded products without symmetry savings gives $t^2(2d+3\dff)$ multiply-adds for the five Gram products versus $3td\dff$ for direct reconstruction, so Gram wins iff $0<t<\tgram=3d\dff/(2d+3\dff)$. With positive live matrix counts $n_G,n_W$ and positive byte widths $b_G,b_W$, Gram saves unpadded matrix storage iff $t_e<\sqrt{n_Wb_W/(n_Gb_G)}\sqrt{d\dff}$ (excluding bucket padding and transient workspace). By the AM--GM inequality, $2d+3\dff\ge2\sqrt{6d\dff}$, giving $\tgram\le\sqrt{3/8}\sqrt{d\dff}$, so the operation test suffices whenever $n_Wb_W/(n_Gb_G)\ge3/8$. Two-pass FG-Lite assumes finite gradients, a nonnegative clipping limit, unchanged weights through each layer's second reconstruction, and an optimizer separable across parameters given the common coefficient, step index, and hyperparameters; counting expert gradient arrays only, peak storage is $LNc_{\mathrm{Lite}}+D$. Our fused Triton implementation accumulates all five products on lower-triangular 64-token tiles without materializing Gram matrices, dispatching experts above $\tgram$ to a grouped matrix product.
\end{proof}

\begin{corollary}[Three regimes per expert]
\label{cor:regimes}
Before any layer-wide fallback, whenever $\bmeta<2db_w$, $\tgram<\tmarg$: skip empty experts, use Gram norms for $0<t_e<\tgram$, transient weight-gradient norms for $\tgram\le t_e\le\tmarg$, and dense accumulators for $t_e>\tmarg$.
\end{corollary}
\begin{proof}
$\tgram=3d\dff b_w/(2db_w+3\dff b_w)$ and $\tmarg=3d\dff b_w/(\bmeta+3\dff b_w)$ share the same numerator, so $\bmeta<2db_w$ forces $\tgram<\tmarg$.
\end{proof}

\subsection{Marginal Promotion and Weak Dominance}
\label{app:hybrid}

\begin{resultbox}
\thmhybrid*
\end{resultbox}

\begin{proof}[Proof of Theorem~\ref{thm:hybrid}]
Let $\mathcal T(S)=\bigcup_{e\in S}I_e$, $\alpha=2db_w$, $\beta=3\dff b_w+\bmeta$, and $\delta=3d\dff b_w$, so $\tmarg=\delta/\beta$ (first integer loads strictly above $\tmarg$: 2,045 visits on Qwen3-30B and 2,046 on OLMoE). Retaining experts $S$ as FG-Full packets and the rest as dense accumulators stores $\mathcal M(S)=(E-|S|)\delta+\alpha|\mathcal T(S)|+\beta\sum_{e\in S}t_e=E\delta+\alpha|\mathcal T(S)|+\sum_{e\in S}(\beta t_e-\delta)$. For $e\in S$, write $S'=S\setminus\{e\}$ and $u_e(S)=|\mathcal T(S)\setminus\mathcal T(S')|\ge0$; subtracting the two byte counts gives:
\begin{equation*}
\mathcal M(S')-\mathcal M(S)=\delta-\alpha u_e(S)-\beta t_e=-\beta(t_e-\tmarg)-\alpha u_e(S).
\end{equation*}
Every promotion with $t_e>\tmarg$ strictly reduces $\mathcal M$ (and $t_e=\tmarg$ never increases $\mathcal M$), so every minimizer $S^\star$ satisfies $t_e\le\tmarg$ on $S^\star$. Removing all experts with $t_e>\tmarg$ sequentially from $\{1,\dots,E\}$ reaches $S_{\mathrm{marg}}=\{e \colon t_e\le\tmarg\}$ with $\mathcal M(S_{\mathrm{marg}})\le\mathcal M_{\mathrm{factored}}$, strictly if any expert was promoted. Taking $\min(\cdot,\mathcal M_{\mathrm{dense}})$ yields $\min(\mathcal M(S_{\mathrm{marg}}),\mathcal M_{\mathrm{dense}})\le\min(\mathcal M_{\mathrm{factored}},\mathcal M_{\mathrm{dense}})$.
\end{proof}

\begin{corollary}[Streaming and amortized compaction]
\label{cor:streaming}
Promoting $e\in S$ once $t_e>\tmarg$ and permanently falling back to dense if the post-promotion cost exceeds $\mathcal M_{\mathrm{dense}}$ enforces weak dominance after every microbatch. Running compaction every $C>1$ microbatches bounds interim payload by $\min(\mathcal M_{\mathrm{factored}},\mathcal M_{\mathrm{dense}}+n_{\mathrm{new}}c_{\mathrm{Full}})$, where $n_{\mathrm{new}}$ is newly arrived tokens since the last check.
\end{corollary}
\begin{proof}
Once fallback occurs, pure Full already exceeds dense and is nondecreasing. Dense therefore remains no larger than either pure mode. Between checks, previously promoted counts stay above threshold, so their removal still cannot increase the current pure Full cost; each new token adds at most $c_{\mathrm{Full}}$ bytes to the last checked payload, proving both bounds.
\end{proof}

\begin{remark}[Local-minimum witness and optimum gap]
\label{rem:optimum}
The per-expert test alone is insufficient: on Qwen3-30B with $N=28{,}800$ tokens split evenly across 16 disjoint 8-expert blocks ($t_e=1{,}800<\tmarg\approx2{,}044.5$), every single promotion raises storage ($u_e=0$) yet $\mathcal M_{\mathrm{factored}}/\mathcal M_{\mathrm{dense}}=1.07574$. Exact minimization of $\mathcal M(S)$ is a shared-cost selection problem \citep{rhys_1970_selection} solvable via one minimum cut \citep{picard_1976_closure}. If $\mathcal T(S_{\mathrm{marg}})$ is empty, $S_{\mathrm{marg}}$ is optimal; otherwise let $\kappa\ge1$ be the minimum retained fanout and $Q=S_{\mathrm{marg}}\setminus S^\star$ for a minimizer $S^\star\subseteq S_{\mathrm{marg}}$. Then $\mathcal M(S_{\mathrm{marg}})-\mathcal M(S^\star)\le\alpha|\mathcal T(S_{\mathrm{marg}})\setminus\mathcal T(S^\star)|\le\alpha\sum_{e\in Q}t_e/\kappa\le\alpha|Q|\delta/(\kappa\beta)\le\alpha\mathcal M(S^\star)/(\kappa\beta)$, giving $\mathcal M(S_{\mathrm{marg}})\le(1+\alpha/(\kappa\beta))\min_S\mathcal M(S)$ (approximately $1.22\times$ on Qwen3-30B for fixed fanout $k=8$ and no promotions).
\end{remark}

\subsection{Distributed and Expert-Parallel Accounting}
\label{app:dist}

\begin{resultbox}
\propdist*
\end{resultbox}

\begin{proof}[Proof of Proposition~\ref{prop:dist}]
Let $\gamma=(P-1)/P$ and $N_{\mathrm{global}}=Pn_{\mathrm{local}}$. Write $D_{\mathrm{wire}}$ and $V_{\mathrm{wire}}$ for the dense buffer and global packet sizes in bytes per layer, including any padding. By T4, each rank sends $\gamma D_{\mathrm{wire}}$ in one Reduce-Scatter and $\GA\gamma D_{\mathrm{wire}}$ in $\GA$ such calls with identical layouts. Packet All-Gather sends $\gamma V_{\mathrm{wire}}$, so it beats All-Reduce iff $V_{\mathrm{wire}}<2D_{\mathrm{wire}}$ and Reduce-Scatter iff $V_{\mathrm{wire}}<D_{\mathrm{wire}}$. For equal chunks without padding, $D_{\mathrm{wire}}=D$ and $V_{\mathrm{wire}}=N_{\mathrm{global}}c$. Dividing by $c$ gives the stated thresholds.

For the remaining storage and timing formulas assume equal chunks without padding. During accumulation, per-microbatch Reduce-Scatter, dense no-sync and FactorGrad retain $D/P$, $D$ and $n_{\mathrm{local}}c$ bytes respectively, excluding reconstruction and final reduced shards. Dense no-sync and FactorGrad each send $\gamma D$ gradient bytes once. With $w$ weight gathers and $\epsilon\in\{0,1\}$ extra gathers for FactorGrad, the total traffic ratio of per-microbatch reduction to FactorGrad is $(\GA+w)/(1+w+\epsilon)$.

For $B,F>0$ with equal compute rates, no overlap or latency, $\mu=3kd\dff$, $q=1$ (Full) or $2$ (Lite), $\rho=\mu B/(Fc)$, and for sharding $P\mid E$ with $E/P$ whole experts per rank and max-to-mean shard skew $\lambda\ge1$:
\begin{align*}
T_{\mathrm{rep}} &= \frac{\gamma N_{\mathrm{global}}c}{B}+\frac{q\mu N_{\mathrm{global}}}{F} < T_{\mathrm{AR}}=\frac{2\gamma D}{B}+\frac{\mu N_{\mathrm{global}}}{PF} \iff N_{\mathrm{global}} < \frac{2N^\star}{1+\frac{qP-1}{P-1}\rho}, \\
T_{\mathrm{shard}} &= \frac{\gamma N_{\mathrm{global}}c}{B}+\frac{q\lambda\mu N_{\mathrm{global}}}{PF} < T_{\mathrm{RS}}=\frac{\gamma D}{B}+\frac{\mu N_{\mathrm{global}}}{PF} \iff N_{\mathrm{global}} < \frac{N^\star}{1+\frac{q\lambda-1}{P-1}\rho}.
\end{align*}
Similarly, replicated reconstruction beats Reduce-Scatter iff $N_{\mathrm{global}}<N^\star/[1+((qP-1)/(P-1))\rho]$. Under ZeRO-3, FG-Lite needs an extra gather of $\gamma D/B$ when reconstructing all experts after resharding (halving the All-Reduce threshold and removing the Reduce-Scatter budget at equal byte width); keeping weights resident or reconstructing only owned experts avoids that gather, though residency must be rechecked on the second clipping pass.
\end{proof}

\lead{Expert parallelism, weight gathers, and distributed clipping.} Under uniform top-$k$ sampling without replacement, $\mathrm{EP}\mid E$, and equal generated counts $n_{\mathrm{local}}=N_{\mathrm{global}}/\mathrm{EP}$, each token reaches a rank with probability $p_{\mathrm{hit}}=1-\binom{E-E/\mathrm{EP}}{k}/\binom{E}{k}$, yielding $r_{\mathrm{EP}}n_{\mathrm{local}}$ expected distinct rows per rank ($r_{\mathrm{EP}}=\mathrm{EP}\cdot p_{\mathrm{hit}}$) and expected-payload crossover $n_{\mathrm{EP},\mathrm{Lite}}^\star=(D/\mathrm{EP})/(2r_{\mathrm{EP}}db_w+k\bmeta)$ (Table~\ref{tab:a5_controls}; on DeepSeek-V3 at $\mathrm{EP}=64$, $1{,}600.4$ vs.\ $784{,}680$ unsharded). Mode-specific Lite RS baselines in Table~\ref{tab:a5_controls} order are 252.8, 1,157.5, 1,361.3, and 23,913.3\,ms; adding one weight All-Gather per layer per step ($(7/8)LD/B$ to both sides) reduces the gradient-only ratios (6.2$\times$--61.4$\times$) to 1.80$\times$--2.06$\times$. Exact distributed global clipping either retains reduced shards ($LD/P$ memory, requiring a scalar norm All-Reduce), releases shards and repeats Reduce-Scatter (adding another gradient exchange), or All-Gathers global packets once for local norm computation.

\FloatBarrier
\section{Implementation Details and Experimental Setup}
\label{app:setup}

The accompanying code repository contains raw per-step logs, all 6,800 decoded completions, and reproduction scripts.

\lead{Software and hardware.} Experiments use PyTorch 2.14.1 (CUDA 13.0), Transformers 5.24.1, DeepSpeed 0.20.4, Triton 3.8.0, and bitsandbytes 0.51.0. Full-model benchmarks use one NVIDIA RTX PRO 6000 Blackwell GPU (94.97\,GiB usable VRAM) on a host with 48 logical CPUs and 176.88\,GiB RAM; the 16-slot pinned comparison used 24 PyTorch CPU threads and 4 copy workers (base ZAYA1 used 48 threads; PCIe generation and NUMA topology were not logged). FP64/FP32 parity checks, OLMoE layer-8 autograd parity, and base OLMoE runs used A100 GPUs.

\lead{Memory-sampling definitions.} Because PyTorch allocators exclude CUDA managed pages under \texttt{PagedAdamW8bit}, we distinguish three host metrics: (i) per-seed peak step-end process \texttt{VmRSS} (Table~\ref{tab:optimizers}'s 3-seed runs and Table~\ref{tab:regimes}), (ii) full-run subprocess \texttt{VmHWM} including checkpoint load, and (iii) maximum system-wide \texttt{/proc/meminfo} \texttt{MemAvailable} drop across the run (reported alongside \texttt{nvidia-smi} peaks in Appendix~\ref{app:controls}).

\lead{Benchmark protocols.}
\begin{itemize}[leftmargin=1.4em,itemsep=1pt,topsep=1pt,parsep=0pt]
\item \leadin{Clipped replays (Table~\ref{tab:replay}).} Independent per-layer weights, 512-token microbatches, GSM8K routes (OLMoE) and Zipf-0.8 routes (DeepSeek-V2-Lite), 3 warmups, 10 timed steps, clipping at norm 1. The timer includes scaling for dense-like arms and stops after computing the coefficient for packet arms; step time includes both.
\item \leadin{Offload and schedules (Table~\ref{tab:regimes}).} SGD (lr $5\times10^{-5}$, seed 2026) with layer checkpointing \citep{chen_2016_checkpointing} after one warmup from restored weights. Times are medians of timed steps; RSS is the maximum step-end process value including warmup, pooled over both launches for SFT. SFT pools two timed steps from each of two opposite-order launches; chunked CE (1,024-token chunks) and unmerged schedules use three timed steps. FG-Full, tested on two schedules, took 5.83\,s on 1F1B and 5.34\,s on 2K RLVR. 1F1B partitions four logical stages ($M=4$, $\GA=8$, $N=4{,}096$) on one GPU without device transfers; RLVR uses four cached rollouts per GSM8K prompt with token-overlap rewards. In a pilot, moving from 2 to 16 pinned slots cut median backward-hook wait from 5,540 to 2.95\,ms with GPU-side norm reduction (99.13\% copy overlap; 98.7\%--99.3\% in SFT and 82.94\% in 1F1B); across fitting SFT launches, FG-Lite peak step-end RSS ranged from 4.0 to 5.5\,GiB, while at 16K microbatches offload used 88.0\,GiB VRAM and FG-Lite OOMed.
\item \leadin{Promotion stress tests (Table~\ref{tab:a3_promotion}).} Pretrained weights, SGD, 512-token microbatches, 1 warmup, 3 timed steps, replacing only selected expert indices with Zipf-1.2 routes while keeping router weights differentiable. Table~\ref{tab:a3_promotion} uses two-pass norms for OLMoE and batched Gram for Qwen3-30B (the full OLMoE sweep tested both); Qwen3-30B Instruct Lite uses two reconstructions with FP64 norm reduction, while fused Gram timings come from replay.
\item \leadin{Instruction tuning (Table~\ref{tab:convergence}).} Both suites merge \texttt{openai/gsm8k} (\texttt{main}, \texttt{train}) and \texttt{DigitalLearningGmbH/\allowbreak MATH-lighteval} (\texttt{train}) into 14,973 rows (14,972 unique normalized questions, zero overlap with the 400 evaluation items). We use the official chat templates, mask prompts (\texttt{ignore\_index=-100}) and pack shuffled examples into four 512-token microbatches per step. Training loss averages over all unmasked target tokens in the step (clip 1, weight decay 0.01). Qwen3-30B-Instruct trains all 30.53B parameters for 150 steps with \texttt{PagedAdamW8bit}, no checkpointing, and cosine lr $5\times10^{-6}\to5\times10^{-7}$ (15-step warmup; zero-shot gate used all 200 GSM8K items and the 15-step Lite pilot used the first 50; paired 3-seed speedup over 2-slot pinned offload was $2.45\pm0.03\times$). OLMoE-Instruct trains 500 steps with Hybrid FP32 AdamW (64\,GiB GPU budget) and cosine lr $10^{-5}\to10^{-6}$ (25-step warmup; zero-shot screened the first 100 items/task, and after two unsuccessful 20-step trials, a 100-step dense calibration selected lr on the first 50 GSM8K items).
\item \leadin{Evaluation and intervals.} We decode greedily on the first 200 test items per task ($\le512$ new tokens). For loss, we mask the prompt and average teacher-forced cross-entropy over the reference answer and EOS, then average equally across items. Strict matching strips commas from the final numeric \texttt{\#\#\#\#} line or trims balanced contents of the final \texttt{\textbackslash boxed} expression; unparsed outputs score zero. Confidence intervals take 95\% percentiles over 5,000 paired two-axis bootstrap draws resampling seeds and items jointly across arms, conditional on the selected schedules.
\item \leadin{Architecture sources and revision prefixes.} Qwen3.6/4-35B-A3B layer shapes ($L{=}40,E{=}256,k{=}8,d{=}2048,\dff{=}512$) come from official model cards (\url{https://qwen.ai/blog?id=qwen3.6-35b-a3b}, \url{https://huggingface.co/Qwen/Qwen4-35B-A3B}); Qwen4 adds about 20B n-gram parameters at layer 2, so combined with its 35B backbone BF16 weights exceed 94.97\,GiB, and Table~\ref{tab:a4_kernels} replays the shared 256-expert layer shape. Revision prefixes are listed below (promotion runs did not log a model revision): \path{Qwen/Qwen3-30B-A3B-Instruct-2507} (\path{0d7cf239}), \path{allenai/OLMoE-1B-7B-0125-Instruct} (\path{b89a7c4b}), \path{Qwen/Qwen3-30B-A3B} (\path{ad44e777}), \path{openai/gsm8k} (\path{740312ad}), \path{DigitalLearningGmbH/MATH-lighteval} (\path{0530c786}), and \path{HuggingFaceH4/MATH-500} (\path{6e4ed1a2}).
\end{itemize}

\FloatBarrier
\section{Additional Experiments and Controls}
\label{app:additional}

\subsection{Numerical Exactness, BF16 Scatter Noise, and Seed-137 Repeatability}
\label{app:numerics}

\begin{figure}[htbp]
\centering
\includegraphics[width=\linewidth]{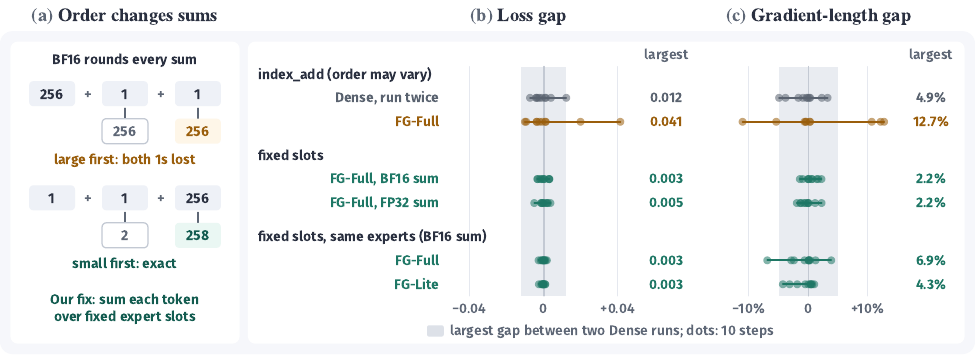}
\caption{\textbf{Summing over fixed slots reduces BF16 drift.} (a) BF16 keeps eight significant bits, so the order of additions can change a sum. (b, c) Gaps from matched Dense runs on OLMoE; gray bands show how far two Dense runs differ. Labels give the requested sum type. The bottom group also replays the selected experts and requests BF16.}
\label{fig:noise}
\end{figure}

Table~\ref{tab:a2_numerics} and Fig.~\ref{fig:noise} separate algebraic exactness from floating-point summation order. FP64 and FP32 multi-batch checks agree to machine precision ($2.66\times10^{-15}$ and $1.05\times10^{-7}$), and OLMoE layer-8 BF16 packets reach 0.999992 cosine with autograd. Against FP32 at $\GA\in\{2,4,8,16\}$, Dense BF16 relative errors were 0.00521, 0.00556, 0.00612, and 0.00700 whereas FG-Full stayed at 0.00490, 0.00489, 0.00491, and 0.00490. In 10-step OLMoE trajectories, replacing \texttt{index\_add\_} in both passes with a sum over fixed slots, requested in BF16, reduces the largest FG-Full loss gap from 0.0413 to 0.0034 and the largest norm gap from 12.73\% to 2.21\%; requesting FP32 gives 0.0051 and 2.22\%. Replaying the selected experts as well does not tighten the norm further: the largest gaps are 6.90\% for FG-Full and 4.27\% for FG-Lite when requesting BF16, and 9.24\% and 4.20\% when requesting FP32, against 4.91\% between two Dense runs.

On Qwen3-30B-Instruct, seed 137 gave identical first-step losses but a norm gap of 0.495\%, above our 0.1\% limit. We stopped FG-Lite before evaluation, raised the limit to $2^{-7}$ and restarted only FG-Lite. The new run gave a first-step gap of 0.458\%. Repeating step 1 without updates (Table~\ref{tab:a2_numerics}) gave 0.704\% total-norm difference for two pinned runs, 0.392\% for two Lite runs, and up to 0.757\% across arms (in a separate host-precision probe, BF16 vs.\ FP32 host accumulation differed by 0.0027\% vs.\ $\approx0.74\%$ across arms). On frozen inputs across all 48 layers, FG-Lite matched per-microbatch Dense to 0.999987 minimum cosine (0.00591 max relative $L_2$, 0.215\% expert norm error). Similarly, in chunked-CE Qwen3-30B SGD at $\GA{=}16$, first-step norm differed by 0.310\% vs.\ Stream+Clip (0.311\% max pairwise), and a no-update BF16 replay changed unordered top-8 expert sets at 17.83\% of positions for $\GA{=}16$ and 15.57\% for $\GA{=}4$ relative to $\GA{=}1$.

{\fittabular\begin{table}[htbp]
\centering
\caption{\textbf{Exactness parity, BF16 scatter noise, and Seed-137 repeatability.} Top: algebraic and frozen-input parity (Qwen3 max rel.\ $L_2$ is 0.00591). Middle: 10-step OLMoE trajectories vs.\ Dense. Bottom: Seed-137 step-1 relative norm differences (\%).}
\label{tab:a2_numerics}
\footnotesize
\setlength{\tabcolsep}{4.2pt}
\begin{tabular}{@{}llr@{}}
\toprule
Parity check & Metric & Value \\
\midrule
FP64 multi-batch & Max abs. err. & $2.66\times 10^{-15}$ \\
FP64 online hybrid & Max abs. err. & $3.33\times 10^{-16}$ \\
FP64 Gram norm & Rel. err. & $0$ \\
FP32 multi-batch & Max rel. err. & $1.05\times 10^{-7}$ \\
OLMoE L8 BF16 autograd & Min cosine & 0.999992 \\
Promoted L0 BF16 & Max rel. (12 runs) & $8.98\times 10^{-3}$ \\
Qwen3 48L frozen BF16 & Min cos / exp. norm & 0.999987 / 0.215\% \\
\bottomrule
\end{tabular}
\par\smallskip
\begin{tabular}{@{}lrrr@{}}
\toprule
OLMoE 10-step variant & Steps & Max $|\Delta$loss$|$ & Max norm gap \\
\midrule
Dense replicate & 10 & 0.0122 & 4.91\% \\
Full atomic & 10 & 0.0413 & 12.73\% \\
Full ordered BF16 & 10 & 0.0034 & 2.21\% \\
Full ordered FP32 & 10 & 0.0051 & 2.22\% \\
Full fixed BF16 & 10 & 0.0028 & 6.90\% \\
Lite fixed BF16 & 10 & 0.0026 & 4.27\% \\
\bottomrule
\end{tabular}
\par\smallskip
\begin{tabular}{@{}lrrrr@{}}
\toprule
Seed-137 step 1 (\%) & Pinned B vs A & Lite B vs A & Lite vs Pinned & BF16 vs FP32 $dX$ \\
\midrule
Total norm & 0.704 & 0.392 & 0.054--0.757 & 0.098--0.295 \\
Expert norm & 0.702 & 0.352 & 0.131--0.832 & 0.059--0.293 \\
Non-expert & 0.705 & 0.421 & 0.00045--0.705 & 0.125--0.297 \\
\bottomrule
\end{tabular}
\end{table}
}

\FloatBarrier
\subsection{Routing Skew and Online Promotion Stress Tests}
\label{app:promo}

\begin{figure}[htbp]
\centering
\includegraphics[width=\linewidth]{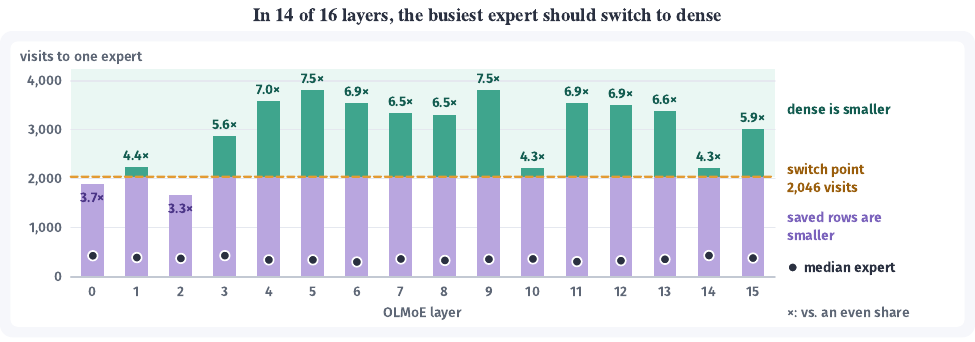}
\caption{\textbf{Real text sends enough tokens to one expert to justify a dense buffer in 14 of 16 OLMoE layers.} Bars show the busiest expert over 4,096 packed GSM8K tokens, dots the median; labels divide the peak by an even share of 512 visits.}
\label{fig:skew}
\end{figure}

Real text concentrates heavily on popular experts: peak loads reach 7.18$\times$--14.21$\times$ the mean load, overloading at least one expert past $\tmarg$ in 14 of 16 OLMoE layers over 4,096 packed GSM8K tokens (Fig.~\ref{fig:skew}, Table~\ref{tab:a3_promotion}). Across 60 replay cells (two shapes, six routing settings, five lengths, three repetitions; expandable segments for 32K Qwen3-30B reruns), all 142,848 prefixes met the payload bound: in Qwen3-30B 32K Zipf replays, pure Full used 1.224$\times$ dense and promotion used 0.541--1.000 (OLMoE at 8K fell from 0.584 to 0.510 on GSM8K and 0.443 on Zipf 1.2), while the separate synthetic sweep in Table~\ref{tab:a3_promotion} reaches 0.431 at exponent 2. Compacting every 16 microbatches instead of every microbatch speeds compaction 5.06$\times$ (27.25 to 5.39\,s) while keeping peak payload at 0.696$\times$ dense. In full-model stress tests (8 OLMoE cells contributing 960 checks plus Qwen's 432 checks = 1,392 total across native and forced routes), promotion saves 4.58\,GiB on OLMoE at 12,288 tokens (0/96 violations) and rescues Qwen3-30B at 20,480 tokens (0/432 violations).

{\fittabular\begin{table}[htbp]
\centering
\caption{\textbf{Routing skew traces, online promotion stress tests, and cadence.} Top: unpadded real routing skew. Second: separate synthetic Qwen3-30B Zipf sweep. Third: full-model Zipf-1.2 promotion (violations/checks). Bottom: Qwen3-30B 32K cadence sweep.}
\label{tab:a3_promotion}
\footnotesize
\setlength{\tabcolsep}{4.0pt}
\begin{tabular}{@{}llrrrr@{}}
\toprule
Model & Text & Valid tok. & Mean & Max & Max/mean \\
\midrule
OLMoE & GSM8K & 33,073 & 4134.1 & 29,683 & 7.18$\times$ \\
OLMoE & MATH500 & 32,900 & 4112.5 & 32,126 & 7.81$\times$ \\
Qwen3-30B & GSM8K & 32,889 & 2055.6 & 29,208 & 14.21$\times$ \\
Qwen3-30B & MATH500 & 33,460 & 2091.2 & 23,025 & 11.01$\times$ \\
\bottomrule
\end{tabular}
\par\smallskip
\begin{tabular}{@{}rrrrrr@{}}
\toprule
Zipf $\alpha$ & $N$ & Max load & Dense exp. & Pure Full & Hybrid \\
\midrule
0.0 & 8K & 581 & 0 & 0.306 & \textbf{0.306} \\
0.0 & 32K & 2,172 & 73 & 1.224 & \textbf{1.000} \\
1.2 & 8K & 7,768 & 7 & 0.306 & \textbf{0.246} \\
1.2 & 32K & 31,062 & 25 & 1.224 & \textbf{0.684} \\
2.0 & 8K & 8,192 & 9 & 0.306 & \textbf{0.193} \\
2.0 & 32K & 32,768 & 19 & 1.224 & \textbf{0.431} \\
\bottomrule
\end{tabular}
\par\smallskip
\begin{tabular}{@{}lllrrr@{}}
\toprule
Stress test & Method & Status & Step (s) & VRAM (GiB) & Violations \\
\midrule
OLMoE 12,288 & Pure Full & OK & 4.35 & 26.51 & $\cdot$ \\
OLMoE 12,288 & Promoted (2-pass) & OK & 4.63 & 21.92 & 0/96 \\
OLMoE 12,288 & FG-Lite & OK & 4.60 & 17.98 & $\cdot$ \\
Qwen3-30B 20,480 & Pure Full & OOM & $\cdot$ & 94.22 & $\cdot$ \\
Qwen3-30B 20,480 & Promoted (Gram) & OK & 34.70 & 88.07 & 0/432 \\
Qwen3-30B 20,480 & FG-Lite & OK & 32.75 & 71.11 & $\cdot$ \\
Qwen3-30B 24,576 & Pure Full & OOM & $\cdot$ & 94.23 & $\cdot$ \\
Qwen3-30B 24,576 & Promoted (Gram) & OOM & $\cdot$ & 91.89 & $\cdot$ \\
Qwen3-30B 24,576 & FG-Lite & OK & 39.37 & 73.38 & $\cdot$ \\
\bottomrule
\end{tabular}
\par\smallskip
\begin{tabular}{@{}rrrrrr@{}}
\toprule
Cadence & Compacts & Time (s) & Speedup & Peak/dense & VRAM (GiB) \\
\midrule
1 & 3072 & 27.25 & 1.00$\times$ & 0.683 & 39.22 \\
4 & 768 & 14.65 & 1.86$\times$ & 0.685 & 39.30 \\
8 & 384 & 9.07 & 3.01$\times$ & 0.688 & 39.37 \\
16 & 192 & 5.39 & \textbf{5.06$\times$} & 0.696 & 39.75 \\
64 & 48 & 1.27 & 21.47$\times$ & 1.224 & 70.88 \\
\bottomrule
\end{tabular}
\end{table}
}

\subsection{Kernel Ablations and 256-Expert Replay}
\label{app:kernels}

Table~\ref{tab:a4_kernels} confirms fused Gram on 256-expert Qwen3.6/4-35B-A3B replays: the 16-bank layout shares weights across 40 layers with independent inputs and gradients (1.53$\times$--1.60$\times$ vs.\ Dense, 1.13$\times$--1.16$\times$ vs.\ Triton $\beta{=}1$, 9.1$\times$--14.9$\times$ less memory, norm error $3.0\text{--}3.1\times10^{-6}$ vs.\ $1.6\text{--}2.1\times10^{-3}$), while \texttt{distinct40} compares only packet methods because 40 distinct layers of weights and dense gradients need $60+60$\,GiB. In Table~\ref{tab:a4_kernels} row order, its two-pass/fused times are 2081.66/1905.19, 3744.14/3575.58, 2115.86/1925.36, and 3828.63/3617.57\,ms (1.05$\times$--1.10$\times$). Across the full nine-arm replay suite behind Table~\ref{tab:replay}, fused FG-Full beat in-place Triton by 1.11$\times$--1.22$\times$ and two-pass reconstruction by 1.03$\times$--1.11$\times$, cutting incremental memory 4.8$\times$--6.8$\times$ at $\GA{=}4$ and 2.8$\times$--3.9$\times$ at $\GA{=}8$ (two-pass FG-Lite cut memory 7.0$\times$--17.3$\times$ with step times between Triton and Dense); the fastest omitted arm (Full batched Gram BF16) took 330.19, 602.01, 617.29, and 1119.31\,ms in Table~\ref{tab:replay} order. Disabling row sharing on two-pass paths adds 1.75\,GiB on OLMoE and 2.03\,GiB on DeepSeek-V2-Lite (+5.75--8.37\,ms/step). The GA=4 OLMoE DeepSpeed staging setup (\texttt{MoeDeferredDwStaging}, \url{https://github.com/deepspeedai/DeepSpeed/pull/9114}), including preallocated dense buffers, used 34.89 incremental GiB.

{\fittabular\begin{table}[htbp]
\centering
\caption{\textbf{256-expert Qwen3.6/4 replay, FG-Lite two-pass replay, and sharing isolation.} Top: Qwen3.6/4-35B-A3B \texttt{bank16} shared-weight mean time (ms) and 40-layer packet-only speedup. Middle: FG-Lite two-pass companion to Table~\ref{tab:replay}. Bottom: GA=4 sharing ablation.}
\label{tab:a4_kernels}
\footnotesize
\setlength{\tabcolsep}{4.2pt}
\begin{tabular}{@{}lrrrrr@{}}
\toprule
Qwen3.6/4 route & Dense & Triton & Fused & Fused GiB & 40L vs. 2-pass \\
\midrule
Zipf 0.8, GA=4 & 2984.4 & 2157.4 & \textbf{1905.9} & 4.18 & \textbf{1.09$\times$} \\
Zipf 0.8, GA=8 & 5700.9 & 4135.0 & \textbf{3571.8} & 6.85 & \textbf{1.05$\times$} \\
Uniform, GA=4 & 2944.7 & 2186.6 & \textbf{1924.1} & 4.18 & \textbf{1.10$\times$} \\
Uniform, GA=8 & 5710.5 & 4195.3 & \textbf{3616.6} & 6.85 & \textbf{1.06$\times$} \\
\bottomrule
\end{tabular}
\par\smallskip
\begin{tabular}{@{}lrrrrr@{}}
\toprule
FG-Lite two-pass & Step (ms) & Clip (ms) & Mem. (GiB) & Norm err. & vs. Dense \\
\midrule
OLMoE GA=4 & 420.0$\pm$0.1 & 92.8 & 1.31 & 1.1e-06 & 1.13$\times$ \\
OLMoE GA=8 & 711.9$\pm$0.4 & 127.1 & 1.88 & 3.2e-06 & 1.25$\times$ \\
DS-V2 GA=4 & 773.8$\pm$0.1 & 156.8 & 1.63 & 3.1e-06 & 1.16$\times$ \\
DS-V2 GA=8 & 1309.0$\pm$0.1 & 206.9 & 2.23 & 3.6e-06 & 1.31$\times$ \\
\bottomrule
\end{tabular}
\par\smallskip
\begin{tabular}{@{}lrrrrr@{}}
\toprule
GA=4 ablation & OLMoE ms & OLMoE GiB & DS-V2 ms & DS-V2 GiB & OLM vs Tri. \\
\midrule
Dense & 469.6 & 13.08 & 892.8 & 28.24 & 0.73$\times$ \\
Triton $\beta{=}1$ & 342.2 & 12.10 & 687.8 & 26.91 & 1.00$\times$ \\
FG-Full shared & 332.2 & 2.81 & 621.7 & 4.14 & 1.03$\times$ \\
FG-Full unshared & 339.3 & 4.56 & 630.0 & 6.17 & 1.01$\times$ \\
FG-Lite shared & 417.7 & 1.31 & 772.7 & 1.63 & 0.82$\times$ \\
FG-Lite unshared & 424.1 & 3.06 & 778.4 & 3.66 & 0.81$\times$ \\
\bottomrule
\end{tabular}
\end{table}
}

\FloatBarrier
\subsection{Matched Controls, Analytical Ring Model, and Gloo Check}
\label{app:controls}

Table~\ref{tab:a5_controls} collects matched optimizer controls and analytical distributed tables. In the separate seed-42 four-step Qwen3-30B control ($N{=}2{,}048$, steps 2--4), 16-slot pinned offload reduced median hook wait (5,002.5 to 3.9\,ms) yet matched 2-slot step time (16.13 vs.\ 16.25\,s), leaving FG-Lite 2.50$\times$ faster (6.46\,s); full-run process \texttt{VmHWM} including setup was 60.75/74.87/57.86/57.86\,GiB for 2-slot, 16-slot, Lite, and Stream+Clip, system \texttt{MemAvailable} drops were 117.04/131.44/58.24/58.24\,GiB, and all four \texttt{nvidia-smi} peaks were 94.97\,GiB. Stream+Clip was fastest at 5.51\,s, but its first-step norm differed by 0.788\% from two slots (loss 1.434902 vs.\ 1.428908) versus 0.095\% (16-slot) and 0.058\% (Lite). Exact max-flow checks on real GSM8K text confirm Hall assignments ($\le768$ tokens/expert) in 48/48 layers at $N\in\{2{,}048,4{,}096,8{,}192\}$ ($t_{\max}=6{,}941$). Earlier blocking pageable-offload diagnostics were far slower (85.6 vs.\ 7.24\,s mean over steps 2--4 on Qwen3-30B paged 8-bit AdamW; at 16K and 32K tokens with full logits, blocking pageable SGD took 5.5$\times$--15.5$\times$ as long as FG-Lite on Qwen3-30B), motivating our 16-slot pinned baseline. In the Table~\ref{tab:regimes} unmerged and chunked schedules, FG-Full achieved 3.27$\times$ over 16-slot offload on 1F1B and 2.23$\times$ on $S{=}2$K cached RLVR, while chunked-CE FG-Lite took 19.97\,s at $\GA{=}16$.

CPU Gloo checked collective counts and rank-zero gradient agreement under simulated sharding on one GPU ($P\in\{2,4,8\}$, $L=3,E=16,k=4,\GA=4$), cutting Reduce-Scatter calls and ideal bytes 4.0$\times$ (12 to 3) within 2\% error. In a separate mixed-precision Gloo probe (512 tokens/rank), rank-zero packet All-Gather took 47.7/224.9\,ms vs.\ 9.9/13.1\,ms for dense All-Reduce at 4/8 ranks. The middle and bottom blocks of Table~\ref{tab:a5_controls} combine single-GPU reconstruction timings with ideal 50\,GB/s ring transfer times and tabulate expected-payload EP Lite limits (Appendix~\ref{app:dist}).

{\fittabular\begin{table}[htbp]
\centering
\caption{\textbf{Optimizer controls, ring times and EP limits.} Bold marks the fastest Qwen3-30B median per schedule (steps 2--4, OS drop in GiB). Middle: 8-rank 50\,GB/s exchange plus rebuild at 2K (ms). Bottom: 2K cuts and EP limits.}
\label{tab:a5_controls}
\footnotesize
\setlength{\tabcolsep}{4.0pt}
\begin{tabular}{@{}lrrrrr@{}}
\toprule
Qwen3-30B control & Step 1 (s) & Steady (s) & Wait (ms) & OS drop & vs. 16-slot \\
\midrule
GA=4\quad Pinned 2-slot & 43.76 & 16.25 & 5002.5 & 117.0 & 0.99$\times$ \\
\phantom{GA=4}\quad Pinned 16-slot & 26.30 & 16.13 & 3.9 & 131.4 & 1.00$\times$ \\
\phantom{GA=4}\quad FG-Lite & 9.66 & \textbf{6.46} & $\cdot$ & 58.2 & 2.50$\times$ \\
\cmidrule{1-6}
GA=1\quad Stream+Clip & 8.33 & \textbf{5.51} & $\cdot$ & 58.2 & 2.93$\times$ \\
\midrule
OLMoE GPU FP32 AdamW & Step 1 (s) & Mean 2--6 (s) & Wait (ms) & VRAM (GiB) & vs. GA=1 \\
\midrule
GA=1 unclipped & 0.68 & 0.50 & $\cdot$ & 91.8 & 1.00$\times$ \\
Lite GA=4 clipped & 1.30 & 1.16 & $\cdot$ & 92.3 & 0.43$\times$ \\
\bottomrule
\end{tabular}
\par\smallskip
\begin{tabular}{@{}lrrrrr@{}}
\toprule
8-rank model (ms) & AR & RS Full & Shard Full & Shard Lite & Full vs. RS \\
\midrule
OLMoE & 478.7 & 253.2 & 41.0 & 19.7 & 8K to 16K \\
Qwen3-30B & 2170.1 & 1155.5 & 106.2 & 73.5 & 16K to 32K \\
Qwen3.6-35B & 2489.2 & 1361.8 & 79.1 & 84.4 & 32K to 64K \\
DeepSeek-V3 & 46802.4 & 23915.6 & 417.0 & 389.3 & $>$128K \\
\bottomrule
\end{tabular}
\par\smallskip
\begin{tabular}{@{}lrrrrr@{}}
\toprule
EP scaling & Full cut & Lite cut & EP=4 Lite & EP=8 Lite & EP=16 Lite \\
\midrule
OLMoE-1B-7B & 2.82$\to$4.80 & 4.36$\to$11.98 & 6,702 & 2,258 & 909 \\
DeepSeek-V2-Lite & 4.48$\to$6.78 & 7.72$\to$18.62 & 10,083 & 3,720 & 1,587 \\
Qwen3-30B-A3B & 5.14$\to$10.27 & 7.57$\to$28.71 & 10,136 & 3,447 & 1,395 \\
Qwen3.6/4-35B-A3B & 7.16$\to$14.98 & 9.22$\to$28.17 & 13,570 & 4,634 & 1,881 \\
\bottomrule
\end{tabular}
\end{table}
}

\FloatBarrier
\subsection{Instruction-Tuning Sensitivity and Base-Model Summary}
\label{app:eval_details}

Table~\ref{tab:a6_eval_details} gives 18 paired 95\% intervals, leave-one-seed-out (LOO) accuracy ranges, nine GSM8K sensitivity intervals and 16 base-model intervals against Dense. After excluding items 0--49, the sensitivity set still contains items screened at zero shot (50--99 for OLMoE and 50--199 for Qwen3-30B). All 43 intervals include zero. On OLMoE-Instruct, FG-Lite shows the widest per-seed GSM8K spread (39.0\%--47.5\%); on Qwen3-30B GSM8K seed 137, both arms answered 186/200 correctly while each solved five items missed by the other (MATH-500 differed at 86 vs.\ 87).

In separate 500-step base-model runs under Hybrid FP32 AdamW (OLMoE-1B-7B base and top-1 ZAYA1-8B \citep{zaya1_2026}, three seeds each), FactorGrad saved 10.0--14.4\,GiB of peak GPU memory. Three-seed mean strict accuracy was at most 10\% amid frequent parse failures, so those runs primarily verified held-out loss trajectories; all 16 paired 95\% intervals in the bottom block of Table~\ref{tab:a6_eval_details} (accuracy in pp, loss in nats) include zero (one at the zero endpoint).

{\fittabular\begin{table}[htbp]
\centering
\caption{\textbf{Paired Instruct, 150-item GSM8K sensitivity, and base-model intervals.} Top: 200-item paired 95\% CIs (5,000 draws) and LOO ranges. Middle: 150-item sensitivity without pilot items. Bottom: 500-step base CIs vs.\ Dense (all 43 include zero).}
\label{tab:a6_eval_details}
\footnotesize
\setlength{\tabcolsep}{3.2pt}
\begin{tabular}{@{}llrrrr@{}}
\toprule
Candidate & Task & $\Delta$Acc. (pp) & LOO (pp) & $\Delta$Parse (pp) & $\Delta$Loss (nats) \\
\midrule
Qwen3 FG-Lite & GSM8K & \(+0.00\;[-2.00,+2.00]\) & \([+0.00,+0.00]\) & \(+0.00\;[-1.50,+1.50]\) & \(+0.00056\;[-0.00025,+0.00139]\) \\
Qwen3 FG-Lite & MATH500 & \(-0.17\;[-2.50,+2.00]\) & \([-0.50,+0.25]\) & \(+0.50\;[-1.83,+2.83]\) & \(+0.00077\;[-0.00030,+0.00174]\) \\
OLMoE FG-Full & GSM8K & \(-0.33\;[-4.50,+3.50]\) & \([-1.00,+0.25]\) & \(-0.33\;[-2.00,+1.50]\) & \(-0.00071\;[-0.00261,+0.00117]\) \\
OLMoE FG-Full & MATH500 & \(-1.17\;[-4.00,+1.50]\) & \([-1.75,-0.25]\) & \(+0.17\;[-4.67,+5.33]\) & \(-0.00002\;[-0.00097,+0.00085]\) \\
OLMoE FG-Lite & GSM8K & \(-1.67\;[-7.17,+3.67]\) & \([-3.25,+0.75]\) & \(-0.50\;[-2.50,+1.50]\) & \(-0.00036\;[-0.00218,+0.00137]\) \\
OLMoE FG-Lite & MATH500 & \(+0.83\;[-2.00,+3.83]\) & \([+0.25,+1.75]\) & \(-0.33\;[-4.50,+4.33]\) & \(-0.00032\;[-0.00113,+0.00053]\) \\
\bottomrule
\end{tabular}
\par\smallskip
\begin{tabular}{@{}llrrrr@{}}
\toprule
150-item GSM8K & $A-B$ & Acc.\ $A/B$ & $\Delta$Acc. (CI) & $\Delta$Parse (CI) & $\Delta$Loss (CI) \\
\midrule
OLMoE & Full $-$ Dense & 46.00 / 44.89 & \([-3.33,+4.89]\) & \([-1.56,+1.11]\) & \([-0.00208,+0.00202]\) \\
OLMoE & Lite $-$ Dense & 43.11 / 44.89 & \([-8.00,+3.78]\) & \([-3.11,+0.89]\) & \([-0.00133,+0.00238]\) \\
Qwen3-30B & Lite $-$ Pinned & 92.67 / 92.67 & \([-2.44,+2.44]\) & \([-1.33,+2.22]\) & \([-0.00053,+0.00155]\) \\
\bottomrule
\end{tabular}
\par\smallskip
\begin{tabular}{@{}llrrrr@{}}
\toprule
Base model & vs.\ Dense & GSM acc. & MATH acc. & GSM loss & MATH loss \\
\midrule
OLMoE base & FG-Full & \([-3.00,+5.67]\) & \([-0.83,+2.67]\) & \([-0.1105,+0.0061]\) & \([-0.0134,+0.0062]\) \\
OLMoE base & FG-Lite & \([-2.00,+6.67]\) & \([-1.33,+1.00]\) & \([-0.1070,+0.0171]\) & \([-0.0064,+0.0127]\) \\
ZAYA1-8B & FG-Full & \([-1.33,+0.00]\) & \([-2.33,+1.00]\) & \([-0.0134,+0.0506]\) & \([-0.0048,+0.0429]\) \\
ZAYA1-8B & FG-Lite & \([-0.50,+2.33]\) & \([-1.67,+2.00]\) & \([-0.0436,+0.0601]\) & \([-0.0003,+0.0291]\) \\
\bottomrule
\end{tabular}
\end{table}
}

In the OLMoE runs in Table~\ref{tab:a7_seed_timings}, all three methods sum expert contributions in a fixed order during training. FG-Full and FG-Lite use batched Gram products for experts with $0<t_e<\tgram$ and grouped gradient products for $t_e\ge\tgram$. On Qwen, FG-Lite reconstructs gradients twice, first for the FP64 norm and then for the update.

{\fittabular\begin{table}[htbp]
\centering
\caption{\textbf{Mean step times (s) by seed for Table~\ref{tab:optimizers}.} Speedups use unrounded means over all steps, including step 1. For Qwen seed 137 we pair the original offload run with the restarted FG-Lite run (Appendix~\ref{app:numerics}).}
\label{tab:a7_seed_timings}
\small
\setlength{\tabcolsep}{5.0pt}
\begin{tabular}{@{}llrrrr@{}}
\toprule
Method & Steps & Seed 42 & Seed 137 & Seed 2026 & Mean \\
\midrule
\multicolumn{6}{@{}l}{\textit{Qwen3-30B Instruct}} \\
Pinned 2-slot & 1--150 & 15.4020 & 15.5562 & 15.7237 & 15.5606 \\
FG-Lite & 1--150 & 6.3166 & 6.4365 & 6.3407 & 6.3646 \\
Pinned / FG-Lite & 1--150 & 2.4383$\times$ & 2.4169$\times$ & 2.4798$\times$ & 2.4450$\times$ \\
\midrule
\multicolumn{6}{@{}l}{\textit{OLMoE Instruct}} \\
Dense & 1--500 & 1.4457 & 1.4496 & 1.4430 & 1.4461 \\
FG-Full & 1--500 & 1.4381 & 1.4347 & 1.4365 & 1.4364 \\
FG-Lite & 1--500 & 1.5159 & 1.5231 & 1.5181 & 1.5190 \\
\bottomrule
\end{tabular}
\end{table}
}

\end{document}